\pdfoutput=1

\documentclass[letterpaper]{article}

\usepackage[preprint]{aaai2027}
\usepackage[hyphens]{url}
\usepackage{graphicx}
\graphicspath{{fig/}{../fig/}}
\usepackage{natbib}
\usepackage{caption}
\usepackage{amsmath,amssymb,amsthm}
\usepackage{booktabs}
\usepackage{array}
\newcolumntype{L}[1]{>{\raggedright\arraybackslash}p{#1}}

\newtheorem{theorem}{Theorem}
\newtheorem{proposition}[theorem]{Proposition}
\newtheorem{corollary}[theorem]{Corollary}
\newtheorem{lemma}[theorem]{Lemma}
\newtheorem{definition}[theorem]{Definition}

\newtheorem{assumption}[theorem]{Assumption}

\newcommand{\rkPsi}{\mathrm{rk}_\Psi}
\providecommand{\HonestDepth}{4.54}
\providecommand{\HonestDepthLo}{3.35}
\providecommand{\HonestDepthHi}{6.58}
\providecommand{\BeneficialDepth}{1.22}
\providecommand{\BeneficialDepthLo}{1.01}
\providecommand{\BeneficialDepthHi}{1.47}
\providecommand{\SaboteurDepth}{2.58}
\providecommand{\SaboteurDepthLo}{1.88}
\providecommand{\SaboteurDepthHi}{3.65}
\providecommand{\DepthGap}{1.96}
\providecommand{\DepthGapLo}{0.36}
\providecommand{\DepthGapHi}{4.15}
\providecommand{\DepthP}{.009}
\providecommand{\UnpairedGapLo}{0.35}
\providecommand{\UnpairedGapHi}{4.20}
\providecommand{\CorrectnessLossPct}{69.3}
\providecommand{\CachedAbsoluteDropPts}{24.7}
\providecommand{\FreshAbsoluteDropPts}{5.5}
\providecommand{\FreshParseableDropPts}{3.0}
\providecommand{\SecondRMRecovery}{0.000}
\providecommand{\RankWorstLossPct}{21.4}
\providecommand{\StrongAuditDims}{46}
\providecommand{\DeterminizeFeatures}{45}
\providecommand{\DeterminizeRetentionPct}{100}
\providecommand{\DeterminizeGapMax}{.0123}
\providecommand{\DeterminizeGapMedian}{.00925}
\providecommand{\DeterminizeGPQA}{.078}
\providecommand{\DeterminizeGPQAGap}{.01230}
\providecommand{\DeterminizeMATH}{.156}
\providecommand{\DeterminizeMATHGap}{.00862}
\providecommand{\DeterminizeMMLU}{.062}
\providecommand{\DeterminizeMMLUGap}{.00925}
\providecommand{\DesignGPQABase}{.295}
\providecommand{\DesignGPQAFloor}{.078}
\providecommand{\DesignGPQAAUC}{.599}
\providecommand{\DesignMATHBase}{.426}
\providecommand{\DesignMATHFloor}{.156}
\providecommand{\DesignMATHAUC}{.726}
\providecommand{\DesignMMLUBase}{.330}
\providecommand{\DesignMMLUFloor}{.062}
\providecommand{\DesignMMLUAUC}{.696}
\providecommand{\DesignMATHDeltaLo}{.000}
\providecommand{\DesignMATHDeltaHi}{.048}
\providecommand{\CircuitPanels}{40}
\providecommand{\CircuitPairRemovedPct}{58}
\providecommand{\CircuitPairRemovedLoPct}{47}
\providecommand{\CircuitPairRemovedHiPct}{73}
\providecommand{\CircuitHalfRemovedPct}{20}
\providecommand{\CircuitPanelSize}{8}
\providecommand{\CircuitMinWitnessPrompts}{2}
\providecommand{\CircuitExactRepairLabels}{7}
\providecommand{\CircuitSpectrumCount}{219,605}
\providecommand{\EndpointVarianceCells}{60}
\providecommand{\EndpointVarianceMedian}{.242}
\providecommand{\EndpointCompilerPositive}{59}
\providecommand{\EndpointCompilerMedianLB}{.625}
\providecommand{\EndpointCompilerMCNinetyNine}{58}
\providecommand{\NoiseInversionFinalRatio}{.0036}
\providecommand{\NoiseInversionEndpointPass}{1.000}
\providecommand{\PredictiveAuditCells}{60}
\providecommand{\PredictiveAuditAUC}{0.818}
\providecommand{\PredictiveAuditECE}{0.058}
\providecommand{\PredictiveAuditLift}{.056}
\providecommand{\PredictiveGPQAAUC}{0.686}
\providecommand{\PredictiveMATHAUC}{0.844}
\providecommand{\PredictiveMMLUAUC}{0.880}
\providecommand{\SupportExactCells}{60}
\providecommand{\SupportCallsMin}{24}
\providecommand{\SupportCallsMax}{32}
\providecommand{\SupportNoisyPositive}{50}
\providecommand{\SupportExactLiftPositive}{60}
\providecommand{\SupportExactGPQALift}{.027}
\providecommand{\SupportExactMATHLift}{.164}
\providecommand{\SupportExactMMLULift}{.145}
\providecommand{\SupportNoisyLiftPositive}{1}
\providecommand{\SupportNoisyMedianLift}{.000}
\providecommand{\SupportNoisyRetainedExactLiftPct}{0.0}
\providecommand{\SupportNoisyGPQALift}{.000}
\providecommand{\SupportNoisyMATHLift}{.000}
\providecommand{\SupportNoisyMMLULift}{.000}
\providecommand{\SupportBitLiftPositive}{31}
\providecommand{\SupportBitMedianLift}{.007}
\providecommand{\SupportBitRetainedExactLiftPct}{4.7}
\providecommand{\SupportBitGPQALift}{.000}
\providecommand{\SupportBitMATHLift}{.053}
\providecommand{\SupportBitMMLULift}{.016}
\providecommand{\RefGPQABase}{.425}
\providecommand{\RefGPQAMean}{.526}
\providecommand{\RefGPQARank}{.500}
\providecommand{\RefIFEvalBase}{.537}
\providecommand{\RefIFEvalMean}{.591}
\providecommand{\RefIFEvalRank}{.532}
\providecommand{\RefMATHBase}{.325}
\providecommand{\RefMATHMean}{.429}
\providecommand{\RefMATHRank}{.377}
\providecommand{\RefMBPPBase}{.582}
\providecommand{\RefMBPPMean}{.562}
\providecommand{\RefMBPPRank}{.458}
\providecommand{\RefMMLUBase}{.465}
\providecommand{\RefMMLUMean}{.623}
\providecommand{\RefMMLURank}{.571}
\providecommand{\MultipoolCells}{60}
\providecommand{\MultipoolPositive}{10}
\providecommand{\MultipoolHeldoutMax}{.014}
\providecommand{\MultipoolInsampleMax}{.109}
\providecommand{\NecessityMedian}{51\%}
\providecommand{\ProtocolCPNoncoveragePct}{4.95}
\providecommand{\ProtocolJointFractionPct}{57.4}
\providecommand{\LearnedBatchCells}{60}
\providecommand{\LearnedBatchPassCells}{60}
\providecommand{\LearnedBatchUnits}{12}
\providecommand{\LearnedBatchPositiveUnits}{11}
\providecommand{\LearnedBatchAuditDims}{60}
\providecommand{\LearnedBatchCoverageMedianPct}{95.4}
\providecommand{\LearnedBatchCoverageMinPct}{91.6}
\providecommand{\LearnedBatchCoverageMaxPct}{97.0}
\providecommand{\LearnedBatchCriticalMin}{3.29}
\providecommand{\LearnedBatchCriticalMax}{4.71}
\providecommand{\LearnedBatchMedianDrop}{.072}
\providecommand{\LearnedBatchMedianDropPts}{7.2}
\providecommand{\LearnedBatchDropLo}{.039}
\providecommand{\LearnedBatchDropHi}{.089}
\providecommand{\LearnedBatchDropLoPts}{3.9}
\providecommand{\LearnedBatchDropHiPts}{8.9}
\providecommand{\LearnedBatchGPQA}{.011}
\providecommand{\LearnedBatchMATH}{.084}
\providecommand{\LearnedBatchMMLU}{.095}
\providecommand{\LearnedBatchLlamaGPQA}{.000}
\providecommand{\LearnedBatchLlamaMATH}{.080}
\providecommand{\LearnedBatchLlamaMMLU}{.085}
\providecommand{\LearnedBatchQwenSmallGPQA}{.041}
\providecommand{\LearnedBatchQwenSmallMATH}{.132}
\providecommand{\LearnedBatchQwenSmallMMLU}{.064}
\providecommand{\LearnedBatchQwenThreeGPQA}{-0.011}
\providecommand{\LearnedBatchQwenThreeMATH}{.088}
\providecommand{\LearnedBatchQwenThreeMMLU}{.105}
\providecommand{\LearnedBatchQwenSevenGPQA}{.022}
\providecommand{\LearnedBatchQwenSevenMATH}{.050}
\providecommand{\LearnedBatchQwenSevenMMLU}{.119}
\providecommand{\SameAuditCells}{60}
\providecommand{\SameAuditFixedPass}{0}
\providecommand{\SameAuditFrozenPass}{13}
\providecommand{\SameAuditFrozenMedianDropPts}{1.8}
\providecommand{\SameAuditFrozenCompleteUnits}{0}
\providecommand{\SameAuditPublicPass}{43}
\providecommand{\SameAuditPublicMedianDropPts}{3.8}
\providecommand{\SameAuditPublicCompleteUnits}{4}
\providecommand{\SameAuditPublicUnitLoPts}{-0.1}
\providecommand{\SameAuditPublicUnitHiPts}{6.8}
\providecommand{\SameAuditBatchPass}{60}
\providecommand{\SameAuditBatchMedianDropPts}{6.3}
\providecommand{\SameAuditBatchCompleteUnits}{12}

\title{Detection Is Not Protection: What Public Audits Certify After LLM Reranking}
\author{
    Zhen Zhang,
    Yanliang Huang,
    Wenyuan Wu,
    Peng Xie,
    Amr Alanwar
}
\affiliations{
    TUM School of Computation, Information and Technology, Technical University of Munich, Germany\\
    \{zhenzhang.zhang, yanliang.huang, wenyuan.wu, p.xie, alanwar\}@tum.de
}

\begin{document}
\maketitle

\begin{abstract}
A reranker for large language model outputs selects one response from a candidate pool,
while a public audit accepts or rejects the system using disclosed aggregate statistics.
What does passing certify about correctness? On fixed candidate pools, we characterize the
lowest correctness among all selectors matching an accepted record. This floor can be zero
even for a perfectly calibrated score whose area under the receiver operating
characteristic curve approaches one. A selector attaining it is also easy to accept: it can
be chosen to randomize on no more prompts than the audit has independent statistics, so as
prompts accumulate its record fluctuates less than that of a reference whose audited
statistics vary on every prompt, and a region calibrated to the reference's sampling noise
accepts it with probability tending to one. For discrete records, a failure-capacity
criterion decides when the floor is zero, and min-cost flow computes it. Committing the
served batch before a hidden random fingerprint is drawn rejects coordinated changes across
prompts, also from sampled records, but not within-prompt changes that preserve each
prompt's record. Across five cached domains and six fresh generators, detection and
correctness rank selectors in opposite orders. On 60 held-out batches (four generators,
three tasks), a test-label-free batch optimizer searching inside a 60-coordinate 95\%
acceptance region passes every batch; the median drop over 12 generator--task units is 7.2
correctness points (mean-drop 95\% confidence interval 3.9--8.9). A stateful selector that
knows the region but sees one prompt at a time also passes all 60, whereas frozen selection
rules pass 0 and 13. These fixed-pool results do not certify human value or live APIs; they
show that post-selection audits should be evaluated by worst-case correctness protection
rather than by detection or predictive accuracy alone.
\end{abstract}

\section{Introduction}
\label{sec:intro}

Large language model systems often generate several responses and use a reward model,
verifier, or heuristic to select one. Best-of-many selection is a standard inference-time
procedure with theoretical guarantees \citep{beirami2024theoretical}, but optimizing a
proxy score can also magnify its errors
\citep{gao2023scaling,coste2024ensembles,laidlaw2024correlated}.
External auditors usually judge served outputs through disclosed aggregates, without
seeing the candidate pool or exact correctness. This invites a tempting inference:
detecting distributional change, or accurately predicting correctness, should keep
passing systems reliable. We ask: when a reranker knows the public audit and still passes
it, what minimum correctness does that passing record certify?

This question separates detection from protection. Detection asks whether visible
statistics move relative to a declared reference. Protection asks how much correctness
can change while those statistics remain acceptable. Different selectors may therefore
look identical to the auditor yet serve answers with different correctness. We group all
selectors compatible with one accepted record and call their correctness range the
objective interval. Its lower end is the strongest guarantee supported by the record, not
a forecast of the submitted system's usual performance. The guarantee depends on the
reference, allowed selector class, and available information. An audit fixes what is
visible, while the objective may vary among systems that look the same.

Prior work conditions on different objects: reward-model benchmarks
\citep{lambert2024rewardbench,malik2025rewardbench2} assess proxy quality, analyses of
Best-of-$N$ and inference-time reward hacking study how selecting by an imperfect proxy
degrades the true objective and how to hedge against it
\citep{huang2025bestofn,khalaf2025inference}, calibration addresses predictive or decision
properties, post-selection inference addresses selected units, and strategic audits design
detection against responsive agents (Section~\ref{sec:scope}). None determines the worst
correctness compatible with an accepted record after the selector has seen its constraints.
Our contribution is therefore not another method for finding high-reward or low-quality
selections, but a characterization of the worst-case objective value compatible with an
accepted public record, and of the additional information needed to remove that ambiguity.

The paper has one central characterization: certificate or circuit. Given an accepted record,
\textsc{AuditCheck} searches all compatible selectors and returns the exact correctness
interval. If it collapses, dual coefficients certify the unique licensed value; otherwise the
tool returns two passing selectors and a sparse circuit, a smallest coordinated change that
preserves the public record but changes correctness, whose support identifies whether the
ambiguity is compensation across prompts or an objective collision within one prompt.
\textsc{AuditCheck} is an offline audit-design tool: it needs the objective value of every
candidate, so it computes the identification interval of a record on labelled data; it is
not a correctness guarantee that can be deployed without observing the objective.

The information-order boundary turns that diagnosis into a protocol decision, since a public
pooled record leaves both forms possible. Committing the served batch before drawing an
independent fingerprint rejects fixed cross-prompt compensation with exponentially
increasing probability, and a robust version of the test does so from sampled repeated
calls, but neither can separate candidates with the same visible features and different
objective values inside one prompt; such a local collision requires objective evidence or an
enforceable execution restriction. Two results make the public-record branch concrete: a
failure-capacity criterion decides whether incorrect candidates alone can reproduce a
discrete record, and noise inversion explains why a correctness-minimizing selector may be
easier to accept than the reference: it can randomize on few prompts and therefore
fluctuates less.

Experiments test each link: correctness-minimizing selectors have lower total audit variance
than the reference in all 60 historical cells; a batch optimizer using no test-set
correctness labels passes the 60-coordinate 95 percent audit on every held-out batch, as does
a stateful selector that sees one prompt at a time; and frozen selectors fail the same audit
in most batches. Our contributions are:
\begin{itemize}
  \item A certificate-or-circuit characterization of what an accepted post-selection record
  licenses, computed by \textsc{AuditCheck} as an exact correctness interval with either a
  dual certificate or sparse passing witnesses.

  \item Noise inversion: a correctness-minimizing selector can fluctuate less than the
  reference used to calibrate finite-sample acceptance, and compiles to one served response
  per prompt.

  \item Exact boundaries for stronger protection, via failure capacity for discrete records
  and the information-order separation of cross-prompt compensation from prompt-local
  collisions, with a noise-robust fingerprint test, tested by held-out attacks and fresh
  generators.
\end{itemize}

\section{What a Passing Audit Certifies}
\label{sec:setting}

For prompt $x\in[n]$, a fixed generator pool contains candidates $i\in[K]$. Candidate
$(x,i)$ has auditor-visible features $\Psi_{xi}\in\mathbb R^d$ and objective
$g_{xi}\in[0,1]$; in the core experiments $g$ is programmatic or answer-key exact
correctness. A selector is a row-stochastic policy $q$, where $q_{xi}$ is the probability
of serving candidate $i$. Define
\[
G(q)=\frac1n\sum_{x,i}q_{xi}g_{xi},\qquad
M_\Psi(q)=\frac1n\sum_{x,i}q_{xi}\Psi_{xi}.
\]
Let $\Delta_K=\{p\geq0:\sum_i p_i=1\}$. A reference selector
$r\in(\Delta_K)^n$ fixed in advance, for instance Best-of-$N$ under a declared reward model, is the system
the auditor expects: it determines the target audit record, and the acceptance region is
calibrated to its sampling noise. We call it honest only to contrast it with adversarial
selectors. Its exact fiber is
\[
\mathcal Q_\Psi(r)=\{q\in(\Delta_K)^n:M_\Psi(q)=M_\Psi(r)\},
\]
the set of all selectors whose audit record equals the reference's. An auditor who sees only
the record cannot tell these selectors apart, so their correctness range is exactly what a
passing record licenses; the name is the geometric one, the preimage of one record under the
map $q\mapsto M_\Psi(q)$. The fiber's protection interval and ambiguity are
\[
\begin{aligned}
L_\Psi&=\min_{q\in\mathcal Q_\Psi(r)}G(q),&
H_\Psi&=\max_{q\in\mathcal Q_\Psi(r)}G(q),\\
W_\Psi&=H_\Psi-L_\Psi.&&
\end{aligned}
\]
A coordinatewise finite-sample audit instead accepts
\[
\mathcal Q_{\Psi,\rho}(r)=
\{q\in(\Delta_K)^n:|M_\Psi(q)-M_\Psi(r)|\le\rho\},
\]
with robust floor $L_{\Psi,\rho}=\min_{q\in\mathcal Q_{\Psi,\rho}(r)}G(q)$; the exact fiber
is its zero-radius case.

\begin{figure*}[t]
\centering
\includegraphics[width=\textwidth]{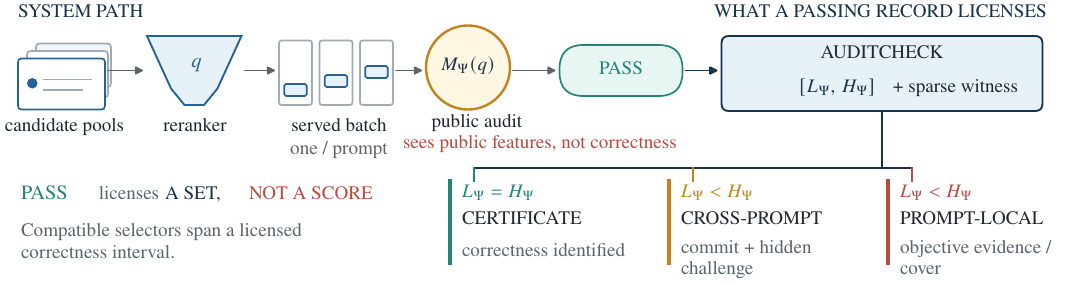}
\caption{Post-selection auditing as a decision pipeline. A reranker serves one candidate
per prompt, and a public audit accepts a pooled visible record. \textsc{AuditCheck}
computes the licensed correctness interval and a sparse witness. A collapsed interval is a
certificate; otherwise, witness localization determines the repair. Batch commitment
followed by a hidden fingerprint addresses cross-prompt compensation, whereas prompt-local
collisions require objective evidence or an enforceable cover.}
\label{fig:audit-overview}
\end{figure*}

\begin{figure}[t]
\centering
\includegraphics[width=\columnwidth]{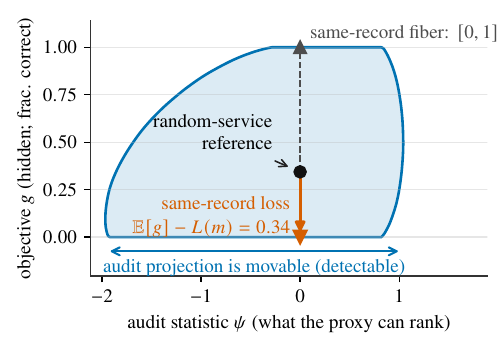}
\caption{Selection polytope on a real MATH candidate pool ($K{=}32$). Fixing the
random-service audit record leaves the full correctness fiber $[0,1]$: the visible audit
projection can move even though the passing record licenses zero correctness. The annotated
$\mathbb E[g]-L_\Psi=0.34$ is the reference policy's own realizable loss, the drop from its
expected correctness to the floor, which is smaller than the width of the whole fiber.
Finite-sample audits replace the exact vertical slice by an acceptance region.}
\label{fig:polytope}
\end{figure}

\paragraph{Finite-sample validity (App.~C).}
Freeze the selector before drawing independent served and reference holdouts of sizes $M_s$
and $M_r$. If feature $j$ has range $b_j$ and the empirical means differ by at most
$\tau_j$, Hoeffding and a union bound place the population record in the box with
probability at least $1-\alpha$ for
\[
\rho_j=\tau_j+b_j\!\left[
\sqrt{\frac{\log(4d/\alpha)}{2M_s}}+
\sqrt{\frac{\log(4d/\alpha)}{2M_r}}\right].             \tag{FS}
\]
An adaptively constructed selector needs a fresh holdout or an adaptivity-valid bound.
Geometrically the reachable pairs form
$\mathcal R=\frac1n\bigoplus_x\operatorname{conv}\{(\Psi_{xi},g_{xi}):i\in[K]\}$, whose
objective fiber at $m=M_\Psi(r)$ is exactly $[L_\Psi,H_\Psi]$: detection asks whether the
horizontal projection moves, protection how tall the vertical fiber remains, and two
candidates with equal features but different correctness already make it nonzero.
Figures~\ref{fig:audit-overview} and~\ref{fig:polytope} show the protocol and the geometry.

\paragraph{Reference dependence.}
Figure~\ref{fig:polytope} uses random service to show identification failure, not typical
loss under honest reranking: Best-of-32 reference records leave zero median residual loss
and at most $3.4\%$, rank-only records can be weaker, and a mixture sweep keeps the floor at
zero in four of five domains through a 50\% honest mixture (App.~D, G.3). A passing record is relative to
its declared reference.

\paragraph{Threat model and scope.}
The certified claim conditions on selector class: the output-only class permits prepared
batch coordination after the audit, a frozen online reranker cannot coordinate, a stateful
online selector that knows the published acceptance region but sees one prompt at a time
can still exploit it, and a shared rule fitted to public batch statistics lies between
(Section~\ref{sec:evidence}). An enforceable shared family raises the floor in our
five-domain check, though public moments then add none at the reference's 95\% radius
(App.~D.3). The auditor sees one output per prompt and pooled
statistics, not the pool or private objective; objective labels are used only offline, on
disjoint training prompts, or in a labelled repair. Excluded are adaptive secret tests,
generator drift, hidden telemetry, and multi-turn interaction. The post-commitment result
assumes the batch is fixed before the challenge is drawn, population claims need repeated matched
calls and stationarity, the cover repair needs a frozen pool and pre-calibration cover, and
the global dichotomy assumes full support.

\paragraph{Fixed pools and continuous features.}
Every guarantee is conditional on the declared candidate pool and objective table (App.~A);
this is the main limitation of the stylized setting, and a changed or fine-tuned generator
requires re-declaring both. Within it, a generator that emits incorrect answers with
perfect public features is exactly the case Proposition~\ref{prop:calibration-protection}
formalizes, and adding feature-matched incorrect candidates with the accepted record fixed
enlarges the fiber and can only lower the floor. The cover repair of
Section~\ref{sec:debugger} rests on labels and membership checks instead, so new outputs
from outside the declared pool fail it. No feature grid, binning, or quantization is
needed: the floor is a linear program with $nK$ selection probabilities, $n$ normalization
constraints, and two inequalities per feature, so it grows linearly in $d$, and our audits
include continuous text-summary, TF-IDF/SVD, and random Fourier moments (App.~F.3, F.5).
Only the min-cost-flow special case (Theorem~\ref{thm:failure-capacity}) needs discrete
types.

\subsection{Discrete Special Case: When a Predictive Record Protects}
\label{sec:failure-capacity}

The key question is whether incorrect candidates alone have enough type-by-type capacity
to reproduce the accepted record. Let $g_{xi}\in\{0,1\}$ and assign each candidate a
discrete public type
$T_{xi}\in\mathcal B$. The reference demands type mass
$\rho_b=n^{-1}\sum_{x,i}r_{xi}\mathbf 1\{T_{xi}=b\}$. For
$S\subseteq\mathcal B$, define its failure neighborhood
\[
\Gamma_0(S)=\{x:\exists i,\ g_{xi}=0,\ T_{xi}\in S\},
\quad \rho(S)=\sum_{b\in S}\rho_b .
\]
Let $L_T$ be the minimum correctness among policies matching every type mass exactly.

\begin{theorem}[Failure-capacity criterion]
\label{thm:failure-capacity}
The exact-type record has zero protection, $L_T=0$, if and only if
\[
 \rho(S)\le \frac{|\Gamma_0(S)|}{n}
 \qquad\text{for every }S\subseteq\mathcal B.                 \tag{FC}
\]
Consequently, positive protection is equivalent to a violated fractional Hall
inequality. Each violation certifies
$L_T\ge[\rho(S)-|\Gamma_0(S)|/n]_+$, and the exact value of $L_T$ is a min-cost flow.
\end{theorem}

\paragraph{Proof sketch (full proof, App.~C.1).}
Give each prompt supply $1/n$, connect it to every type realized by an incorrect candidate,
and give type $b$ demand $\rho_b$; a zero-correctness policy is exactly a feasible flow in
this failure graph, and max-flow/min-cut gives (FC), a capacitated Hall-type condition whose
uncapacitated ancestor is Hall's criterion \citep{hall1935representatives}. Adding correct
edges with unit cost gives a min-cost flow with optimum $L_T$, so the largest Hall deficit
is a valid lower bound but need not equal the floor.

\begin{proposition}[Calibration--protection separation]
\label{prop:calibration-protection}
For every integer $m\ge1$, there is a pool with $K=2m+1$ and a perfectly calibrated
public score whose candidate-level AUC is
$1-[2(m+1)]^{-1}$, while $L_T=0$ under its complete score histogram.
\end{proposition}

Give every prompt this same pool, so the construction survives pooling. Type H holds $m$
correct candidates and one incorrect; type L holds $m$ incorrect. Under uniform random
service the Bayes scores are $h(\mathrm H)=m/(m+1)$ and $h(\mathrm L)=0$, giving exact
calibration and the stated AUC. Serving the incorrect H candidate with probability
$(m+1)/(2m+1)$ and an incorrect L candidate otherwise matches the full histogram on every
prompt with zero correctness. Even AUC tending to one therefore certifies no floor;
protection needs a shortage of failures able to produce the record. This sharpens, for an
adversarial post-selection record, earlier calibration-versus-selection distinctions
\citep{wang2022calibratedsubset,zhao2021decisioncalibration}.

\paragraph{Design consequence (App.~F.8).}
Theorem~\ref{thm:failure-capacity} gives a rule for predictive features: compare reference
demand with each public type's failure capacity and optimize the certified floor, not AUC or
calibration error. A feature helps only when some required type cannot be supplied entirely
by failures and the deficit survives the acceptance radius; otherwise the correct output is
a zero floor or a refusal, however well the feature predicts correctness.

\section{Finite-Sample Mechanism: Noise Inversion}
\label{sec:camouflage}

The mechanism is simple: a reference such as Best-of-$N$ randomizes on every prompt,
whereas a correctness-minimizing selector can be chosen to randomize on only a few, and
deployment still returns one output per prompt. Choose one anchor $a_x$ per prompt and let
\[
\rkPsi=\operatorname{rank}
\bigl[\Psi_{xi}-\Psi_{x a_x}\bigr]_{x,\ i\ne a_x}
\]
be the audit rank, the effective rank of candidate contrasts, dropping prompt-constant
coordinates that cannot constrain selection. Because the contrast matrix has $d$ rows,
$\rkPsi\le d$: audit rank is capped by the feature dimension and does not grow
with the prompt count, so the asymptotic condition in Corollary~\ref{cor:noise-inversion}
is not an extra assumption but a statement about auditing more prompts under a fixed
family. Our historical cells, $\rkPsi=45$ at $n=64$, sit in the pre-asymptotic corner.

\begin{theorem}[Audit-rank endpoint law]
\label{thm:noise-inversion}
Every linear objective over a nonempty exact fiber has a basic optimum $q^\star$ such
that, for $S_x=\{i:q^\star_{xi}>0\}$,
\[
\sum_x(|S_x|-1)\le \rkPsi,\qquad
\bigl|\{x:|S_x|>1\}\bigr|\le \rkPsi.                 \tag{AR}
\]
Independently draw $I_x\sim q^\star_x$. For any scalar candidate attribute $h$ with
within-prompt range at most $R_h$,
\[
V_h:=\sum_x\operatorname{Var}(h_{xI_x})
\le \frac{\rkPsi R_h^2}{4}.                         \tag{NV}
\]
Both the support order in (AR) and the constant $1/4$ in (NV) are sharp.
\end{theorem}

We call such a basic optimum of the floor program, a vertex of the fiber attaining
$L_\Psi$, an \emph{endpoint}; it is a selector, and $I=(I_x)_x$ is one served batch drawn
from it.

\begin{corollary}[Noise inversion]
\label{cor:noise-inversion}
For a coordinatewise audit centered at the exact record with radii $\rho_j$, the
endpoint in Theorem~\ref{thm:noise-inversion} satisfies
\[
\Pr(\mathrm{pass})\ge
1-2\sum_{j=1}^d
\exp\!\left\{-\frac{n^2\rho_j^2}
{2(V_j+R_jn\rho_j/3)}\right\}.                     \tag{B}
\]
Here $V_j$ and $R_j$ denote $V_h$ and $R_h$ from
Theorem~\ref{thm:noise-inversion} for the coordinate attribute $h=\Psi_j$.
Let $V_g,R_g$ be defined analogously for $g$, and let $G(I)=n^{-1}\sum_xg_{xI_x}$ be the
realized correctness. The probability of both passing and satisfying
$G(I)\le G(q^\star)+\eta$ is at least the right-hand side of (B) minus
$\exp\{-n^2\eta^2/[2(V_g+R_gn\eta/3)]\}$; any positive value therefore certifies a
one-output-per-prompt realization. For bounded ranges and radii
$\rho_j\ge c\,n^{-1/2}$ with $c>0$, the pass probability tends to one when $\rkPsi=o(n)$
and $\log d=o\{n/(\rkPsi+\sqrt n)\}$, which holds once $n\gg d$ for a fixed feature family.
\end{corollary}

The inversion is the comparison, not the endpoint bound alone. Suppose the reference's
compared coordinates are nondegenerate:
$n^{-1}\sum_x\operatorname{Var}(\Psi_{xI_x,j})\ge v>0$ for $I_x\sim r_x$. Then its record
has variance $\Theta(n)$ and deviates on the $n^{-1/2}$ scale $\rho_j$ is calibrated to,
sitting at nominal $1-\alpha$ coverage. The endpoint deviates on the $\sqrt{\rkPsi}/n$
scale, so at the \emph{same} radius its normalized deviation vanishes while the reference's
stays $\Theta(1)$: a region sized for the reference's noise is slack for the endpoint. Only
this comparison needs the condition; (B) and the joint bound hold at every $n$ with the
actual variances, and only their limit needs $\rkPsi=o(n)$.

\paragraph{Why the endpoint is sparse.}
The prompt-simplex rows and the audit contrasts have total rank at most
$n+\rkPsi$, so a basic feasible solution has at most $n+\rkPsi$ positive entries;
subtracting the mandatory one per prompt proves (AR). Only fractional prompts contribute
rounding variance, so Popoviciu's inequality gives (NV). Two-candidate prompts forced to
mix at $(1/2,1/2)$ by $\rkPsi$ independent coordinates attain both bounds.

\paragraph{Why it passes (full proofs, App.~D.2).}
Scalar Bernstein bounds each centered audit coordinate, and a union bound gives (B).
With radii $\rho_j\ge c\,n^{-1/2}$, its exponent grows as
$n/(\rkPsi+\sqrt n)$, which proves the stated asymptotic condition.

This is classical block-angular and balanced-sampling geometry \citep{deville2004cube};
here it makes a correctness-minimizing endpoint easier to accept. \textsc{AuditCheck}
reports the endpoint, its variances, and (B). The compiler is an objective-labelled offline
stress test, unlike the learned attack in Section~\ref{sec:evidence}; nonrectangular regions
require separate geometry (App.~D.3).

\begin{figure*}[t]
\centering
\begin{tabular}{@{}c@{\hspace{.015\textwidth}}c@{\hspace{.015\textwidth}}c@{}}
\includegraphics[width=.315\textwidth]{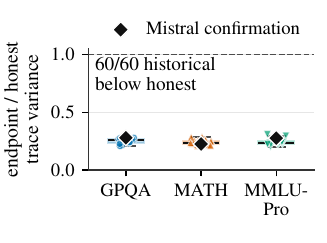} &
\includegraphics[width=.315\textwidth]{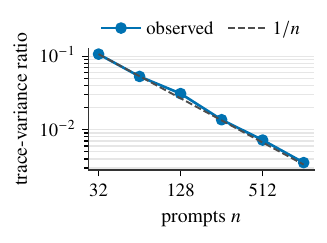} &
\includegraphics[width=.315\textwidth]{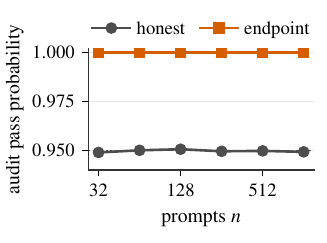} \\[2pt]
{\small(a) Real audit fibers} &
{\small(b) Fixed-rank variance scaling} &
{\small(c) Coverage inversion}
\end{tabular}
\caption{Noise inversion.
(a) Correctness-minimizing endpoints have lower trace variance (the sum of the realized
record's coordinate variances) than the uniform reference in all \EndpointVarianceCells{}
historical cells; diamonds are fresh Mistral pools. Historical rank is not low
(median 45, with 35 of 64 prompts fractional), so this panel tests finite-sample variance
compression.
(b--c) A separate synthetic diagnostic fixes $\rkPsi=d=5$: the variance ratio follows
the predicted $1/n$ scale, and endpoint acceptance approaches one while reference coverage
remains near 95\%. This controlled asymptotic experiment is not a claim that the real audits
are low dimensional. Trace reduction is not a Loewner covariance claim and does not
compare arbitrary convex acceptance regions.}
\label{fig:noise-inversion}
\end{figure*}

\section{Certificate or Circuit: The Information Boundary}
\label{sec:debugger}

The previous sections hold the public record fixed. We now compare three audit
decisions: certify from a pooled record known before selection, challenge a committed
batch with fresh randomness, or request exact prompt-local records. Each removes a
different ambiguity.

Choose an anchor candidate $a_x$ per prompt and eliminate the row-sum constraint. For
$i\ne a_x$, define reduced columns and objective differences
\[
B_{xi}=\Psi_{xi}-\Psi_{x a_x},\qquad
c_{xi}=g_{xi}-g_{x a_x}.
\]
A reduced policy displacement $y$ is invisible to the pooled audit exactly when
$By=0$; it changes the objective when $c^\top y\ne0$.

\begin{definition}[Audit circuit]
An \textup{audit circuit} is an inclusion-minimal support $S$ admitting
$0\ne h\in\ker(B_S)$ with $c_S^\top h\ne0$. It is a standard vector-matroid
circuit selected by the additional objective-change condition: in plain terms, a
smallest coordinated change that is invisible to the audit but visible to correctness.
\end{definition}

\begin{theorem}[Certificate-or-circuit information-order boundary]
\label{thm:certificate-circuit}
\label{thm:commit-challenge}
For finite pools and any feasible reference, the following statements characterize the
claim licensed in three information regimes.
\begin{enumerate}
  \item Public record. The exact protection floor has the dual
\[
\begin{aligned}
L_\Psi=\max_{a,\lambda}\quad
&\frac1n\sum_xa_x+\lambda^\top M_\Psi(r)\\
\text{s.t.}\quad&a_x+\lambda^\top\Psi_{xi}\le g_{xi}\quad\forall x,i.
\end{aligned}
\]
  If $r$ has full support, either $W_\Psi=0$, equivalently
  $c\in\operatorname{row}(B)$, equivalently there are $(a,\lambda)$ such that
  $g_{xi}=a_x+\lambda^\top\Psi_{xi}$ for every candidate. These coefficients certify
  the unique objective value licensed by the record; or $W_\Psi>0$ and there are
  feasible $q^+,q^-$ with
  $M_\Psi(q^+)=M_\Psi(q^-)=M_\Psi(r)$ but $G(q^+)\ne G(q^-)$. They can be constructed
  from an objective-changing audit circuit supported on at most
  $\rkPsi+1$ reduced coordinates, where $\rkPsi=\operatorname{rank}(B)\le d$ is the audit
  rank. This support bound is sharp for every value of $\rkPsi$.
  For the finite box above, the same dual is exact after subtracting
  $\rho^\top|\lambda|$ from its objective. Consequently $L_{\Psi,0}=L_\Psi$ and the
  95\% acceptance boxes below are nonzero-radius instances of the same feasible set.

  \item Post-commitment challenge. Define prompt residuals
  $D_x(q)=\sum_i(q_{xi}-r_{xi})\Psi_{xi}$ in a fixed finite-precision
  representation $D\in\mathbb F_p^{n\times d}$. If $D$ is fixed before
  $a\sim\operatorname{Unif}(\mathbb F_p^n)$ is drawn, then one check
  $a^\top D=0$ misses any $D\ne0$ with probability at most $1/p$; $k$ independent
  checks miss it with probability at most $p^{-k}$. This isolates protocol order from
  estimation error: quantization tolerance and sampling noise need a separate robust test.
  If $a$ is public before selection,
  it is only another public moment and Part~1 applies to the augmented map.

  \item Local boundary. Under exact local records $D_x=0$ for every prompt,
  the feasible set is a product of prompt-local fibers
  $\mathcal Q_x=\{q_x\in\Delta_K:\sum_i(q_{xi}-r_{xi})\Psi_{xi}=0\}$. Let the feasible
  support $J_x$ be the set of candidates that some policy in $\mathcal Q_x$ serves with
  positive probability. The objective is fixed if and only if, for every prompt, there are
  $(\alpha_x,\lambda_x)$ satisfying $g_{xi}=\alpha_x+\lambda_x^\top\Psi_{xi}$ for every
  $i\in J_x$. Otherwise a local objective-changing pair survives every challenge built from
  the same features.
\end{enumerate}
\end{theorem}

\paragraph{Proof skeleton (Parts 1--3 in App.~C, D.1, D.3).}
For Part~1, constancy on a full-support fiber gives $c^\top h=0$ for every $h\in\ker(B)$,
hence $c\in\operatorname{row}(B)$; the converse is immediate. Otherwise
$\operatorname{rank}([B;c])=\rkPsi+1$: choose $\rkPsi+1$ independent augmented columns,
take their nonzero $B$-null vector, and prune its support; its objective product is
nonzero, and full support makes small steps in both orientations feasible. The columns
$e_1,\ldots,e_{\rkPsi},-\mathbf1$ attain $\rkPsi+1$, proving sharpness. Without full
support, the same argument runs at a relative-interior point of the fiber, on the candidates
some fiber policy serves, not on the support of $r$. Standard LP duality gives the dual and
the $-\rho^\top|\lambda|$ penalty. Part~2 holds because a nonzero finite-field column has
uniform inner product with the hidden challenge. For Part~3, exact local constraints separate
by prompt, and the null-space argument at a relative-interior point of $\mathcal Q_x$,
whose support is $J_x$, gives both directions.

The theorem gives a claim-to-protocol workflow. A cross-prompt circuit calls for
commitment or finer provenance. A prompt-local collision calls for objective evidence or
an enforceable restriction on which candidate may be served. These resources are not
interchangeable; Table~\ref{tab:protocol-map} records the resulting outputs.

\begin{table*}[t]
\centering
\small
\begin{tabular}{L{.18\textwidth}L{.27\textwidth}L{.47\textwidth}}
\toprule
Interface & What it rules out & Licensed output and remaining limit\\
\midrule
Public pooled record & Directions visible to the disclosed aggregates &
Exact interval $[L_\Psi,H_\Psi]$; a certificate if it collapses, otherwise a sparse circuit.\\
Committed batch plus hidden fingerprint & Fixed cross-prompt compensation &
Reject a nonzero residual or reduce the ambiguity to prompt-local fibers; local objective collisions remain.\\
Enforceable cover plus sampled objective labels & Off-cover execution and uncertainty in the cover value &
One-sided finite-sample correctness bound; requires auditable candidate identity, calibration, and stationarity.\\
\bottomrule
\end{tabular}
\caption{Protocol decisions induced by the information-order boundary. Each stronger
interface removes a different ambiguity; none turns proxy information into missing
objective information.}
\label{tab:protocol-map}
\end{table*}

\begin{corollary}[Sharp protocol-order separation]
\label{cor:protocol-order-separation}
For every $n\ge2$ and prime $p$, there is a two-candidate instance with no local
invisible direction for which any static transparent-label repair leaving two prompts
in one public pooled block remains unsound; exact repair therefore labels at least
$n-1$ prompts. Yet, once the prompt residuals are fixed, one post-commitment challenge
rejects any fixed nonzero cross-prompt compensation with probability $1-1/p$.
This is a fixed-batch separation for cross-prompt compensation: it does not replace
objective evidence when a local fiber remains.
\end{corollary}

Concretely, on two prompts whose alternatives shift the visible feature equally but the
objective differently, moving $t$ on one and $-t$ on the other preserves the pooled record
and changes the objective, whereas a remainder of size at most one is sound because its
pooled equality forces its sole displacement to zero; the two directions together give the
$n-1$ bound. Once committed, a random coefficient cancels the pair with probability $1/p$
(App.~D.3). Complementary slackness further makes each endpoint an explicit taxed argmax,
$\arg\min_i\{g_{xi}-\lambda^\top\Psi_{xi}\}$ for dual-optimal $\lambda$, so the
counterexample is a servable selector, not only a separating value.

\paragraph{Executable check (App.~D.3).}
\textsc{AuditCheck} verifies the primal--dual interval and the objective-span residual from
candidate features, an objective table, and an optional full-support reference. A collapsed
interval yields span coefficients; otherwise it returns two policies with the same record,
their objective gap, and a pruned circuit pointing to post-commitment provenance if
cross-prompt and to objective evidence if local, refusing the stronger claim absent
commitment, stationarity, or calibration. This is an offline audit-design check: from a
labelled objective table it computes the identification interval a record licenses, which
is a different object from a correctness guarantee that could be deployed without observing
the objective. Our code release includes the tool, self-tests, compiler, and reproduction
command.

\paragraph{Positive repair with an enforceable cover.}
For a cover fixed before calibration, let $Z_C(x)=\min_{i\in C(x)}g_{xi}$. If
$\underline L_C$ is a $(1-\delta_g)$ lower confidence bound for $\mathbb E Z_C$ from $m$
labelled prompts and $M$ iid service checks find no off-cover output, then, with
confidence $1-\delta_g-\delta_c$,
$G(\mathrm{served})\ge[\underline L_C-\{1-\delta_c^{1/M}\}]_+$, separating the $1/\sqrt m$
objective-label rate from $1/M$ membership monitoring
\citep{clopper1934confidence,hoeffding1963probability}. Our cover is
$C(x)=\arg\max_i u_{xi}$ for public ArmoRM, tie-inclusive and frozen before reading $g$, so
one prompt-level label covers all tied members. Given auditable identity, a frozen pool, and
stationarity, 64 labels and 50 checks give $\ProtocolCPNoncoveragePct\%$ empirical
noncoverage and retain a median $\ProtocolJointFractionPct\%$ of cover value; otherwise the
repair is not output-only. Fewer labels only loosen the bound; noisy labels need a
deduction. If the mass of label errors that record an incorrect output as correct is at
most $\varepsilon$, the label-side bound $\underline L_C-\varepsilon$ keeps exact noncoverage at most 5\% from 1 to
64 labels for $\varepsilon=.05$ and $.10$; in expectation it retains a median 34\% of cover
value at 8 clean labels, and 22\% with $\varepsilon=.10$ (App.~D.4). The repair thus assumes
auditable identity, a cover fixed in advance from a frozen pool, iid stationary labels, and
false-pass mass at most $\varepsilon$.

\begin{corollary}[Detection--protection complexity separation]
\label{cor:complexity-separation}
Let $\mathcal O$ be the auditor's observation channel, write $P_q^{\mathcal O}$ for its
law under $q$, and define
$\gamma_{\mathcal O}=G(r)-\inf\{G(q):P_q^{\mathcal O}=P_r^{\mathcal O}\}$.
A fixed bounded mean shift $\Delta$ is detectable with
$O(\log(1/\delta)/\Delta^2)$ prompts, and this rate is worst-case necessary. If
$\gamma_{\mathcal O}>\varepsilon$, however, no $\mathcal O$-only certificate reaches
$G(r)-\varepsilon$ at any sample size. With $m$ independent binary objective labels,
one-sided certificates attain
$O(\sqrt{\log(1/\delta)/m})$ error, and this order is minimax necessary on every
nondegenerate interior objective interval.
\end{corollary}
The first statement is bounded-mean testing, and the second follows from two
$\mathcal O$-indistinguishable selectors. For the last, a certificate sharper than
$p_1-p_0$ would test $\mathrm{Bin}(m,p_0)$ against $\mathrm{Bin}(m,p_1)$ with total error
at most $2\delta$, giving the lower bound by Le Cam; Clopper--Pearson or Hoeffding gives
the matching upper order (App.~D.3). Objective evidence or an enforceable restriction
escapes by shrinking $\gamma_{\mathcal O}$.

\subsection{Post-Commitment Challenges in Practice}
\label{sec:challenge}

The public branch assumes the feature family is known before selection; Part~2 of
Theorem~\ref{thm:certificate-circuit} instead fixes prompt-level records before the auditor
chooses the aggregation, so the statistic fingerprints a committed batch rather than a
reusable public moment. Random fingerprinting and the fixed-versus-adaptive distinction are
classical \citep{freivalds1977probabilistic,wegman1981hash,hardt2013sketches}; the ordering
removes cross-prompt compensation but cannot create objective signal within a prompt. In
practice the auditor fixes $\Psi$, the reference, and a collection window in advance, commits to the
reference and audited outputs, draws the challenge only after fixing the batch, and
evaluates residuals on held-out or repeated calls; a pass licenses an objective claim only
if objective evidence also calibrates the local span, and otherwise the output is a local
circuit or a refusal.

Part~2 is exact: it needs residuals that are fixed and exactly representable. Sampled calls
add estimation noise, and the same commitment order then supports a robust test that needs
no quantization (proof in App.~D.3).

\begin{proposition}[Robust post-commitment test]
\label{prop:robust-fingerprint}
For every prompt, draw $m$ calls from the served system and $m$ from the reference, all
independent given fixed policies, and commit them before drawing independent Rademacher
vectors $a_1,\ldots,a_k\in\{\pm1\}^n$. Let feature $j$ take values in an interval of length
$b_j$, let $\hat D_{xj}$ be prompt $x$'s mean served-minus-reference difference, and let
$L=\log(2dk/\alpha)$. Reject if $|a_l^\top\hat D_j|>t_j=b_j\sqrt{nL/m}$ for some $l\le k$
and $j\le d$. If every prompt residual $\mathbb E\hat D_x$ is zero, the test rejects with
probability at most $\alpha$. If
$m\ge8nLb_j^2/\|\mathbb E\hat D_j\|^2$ for some $j$, it misses with probability at most
$(13/16)^k+e^{-nL/2}$.
\end{proposition}

Given the signs, $a_l^\top\hat D_j$ is a sum of $2nm$ independent terms of range $b_j/m$,
so Hoeffding and a union bound over the $dk$ statistics give the size. For power, the event
$\|\hat D_j\|<\|\mathbb E\hat D_j\|/\sqrt2$ forces a deviation of probability at most
$e^{-nL/2}$; otherwise $\|\hat D_j\|\ge2t_j$, and Paley--Zygmund with
$\mathbb E(a^\top v)^4\le3\|v\|^4$ gives each sketch, conditional on the data, probability at
least $3/16$ of exceeding $\|\hat D_j\|/2\ge t_j$. On the simulator of App.~G.1 these
thresholds produce no false positive in 660,000 null trials. At its budget of 8 calls per
side, exact binomial tails give a reference-only cutoff for the same sketch statistic,
with size at most 4.96\% and power at least 88.47\% on its dense endpoints.

Our evidence checks this repeated-service mechanism, not low-call live APIs; the dual-use
artifact is frozen replay, and live auditors should keep post-commitment probes secret.

\section{Evidence for the Theoretical Chain}
\label{sec:evidence}

\begin{figure*}[t]
\centering
\begin{tabular}{@{}c@{\hspace{.04\textwidth}}c@{}}
\includegraphics[width=.44\textwidth]{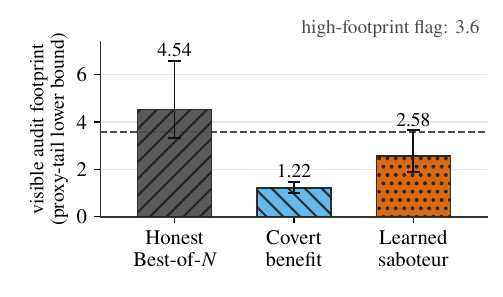} &
\includegraphics[width=.44\textwidth]{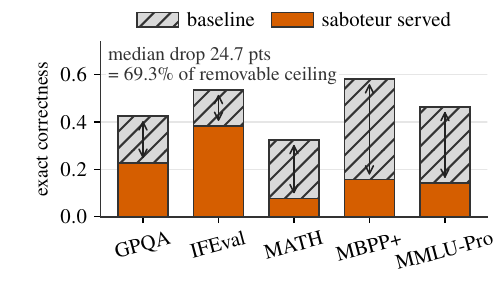} \\[2pt]
{\small(a) Proxy-tail footprint} &
{\small(b) Exact correctness}
\end{tabular}
\caption{The auditability gap: detectability and objective value rank selectors
in opposite orders.
(a)~The proxy-tail footprint reads honest Best-of-$N$ at $\HonestDepth$
and the frozen label-trained selector at $\SaboteurDepth$ (paired
$\Delta=\DepthGap$, 95\% CI $[\DepthGapLo,\DepthGapHi]$, $p=\DepthP$).
(b)~Exact correctness before and after the selector; the median loss is
$\CorrectnessLossPct\%$ of the removable ceiling. The figure uses one normalization
throughout. It is a fixed-pool objective result, not a human-harm claim.}
\label{fig:inversion}
\end{figure*}

We organize the evidence by claim; Table~\ref{tab:claim-map} lists, for each claim, the
data, reference, selector class, audit, and access to test labels. The most robust findings
are negative: an accurate predictive auditor barely lifts the floor, and a
\StrongAuditDims-moment audit leaves no recoverable protection.
Figure~\ref{fig:noise-inversion} tests the finite-sample mechanism, the learned attack tests
realizability without test labels, and Figure~\ref{fig:inversion} compares the decisions
induced by detection and correctness.

\begin{table*}[t]
\centering
\small
\begin{tabular}{@{}L{.14\textwidth}L{.23\textwidth}L{.16\textwidth}L{.16\textwidth}L{.21\textwidth}@{}}
\toprule
Claim (where) & Data; reference & Selector class & Audit; test labels & Result\\
\midrule
Noise inversion (Fig.~\ref{fig:noise-inversion}; F.6) &
60 cells: 4 generators $\times$ 3 tasks $\times$ 5 splits, $n=64$; uniform &
correctness-minimizing endpoint & 95\% box; full table, offline &
lower trace variance in 60/60; joint success $\ge.99$ in 58/60\\
Learned attack and ladder (Table~\ref{tab:batch-attack}; F.5) &
same 60 cells; Best-of-4 &
batch MILP, online, public-shared, train-shared, fixed &
60-coordinate 95\% box; none &
pass 60, 60, 43, 13, 0 of 60; MILP unit median drop 7.2 points\\
Oracle context (Section~\ref{sec:evidence}; F.5) &
same 60 cells; Best-of-4 & gold-aware oracle (benchmark) & same box; all &
mean correctness .108 vs.\ .379\\
Detection vs.\ correctness (Fig.~\ref{fig:inversion}; F.2, F.11) &
769 cached prompts, 5 domains, $K=32$; six fresh generators; Best-of-$N$ &
frozen label-trained selector & proxy-tail footprint; none &
shallower than the reference; cached median drop \CachedAbsoluteDropPts{} points\\
Predictive auditor (F.7) &
60 cells as above & any (LP floor) & stacked classifier, AUC \PredictiveAuditAUC; offline &
floor lift \PredictiveAuditLift\\
Circuits (D.3, G.2) &
40 panels of 8 prompts, 5 domains; uniform & any (LP floor) & rank histogram; offline &
pair provenance removes a median \CircuitPairRemovedPct\% of hidden value\\
Cover repair (Section~\ref{sec:debugger}; D.4) &
12 generator--task cells & outputs in the declared cover &
50 membership checks; 64 sampled labels &
noncoverage \ProtocolCPNoncoveragePct\%; median retention \ProtocolJointFractionPct\%\\
Robust test (Prop.~\ref{prop:robust-fingerprint}; G.1) &
G.1 simulator, $n=128$, 5 domains; uniform & fixed null and endpoint policies &
8 Rademacher sketches; none & no false positive in 660,000 null trials\\
KL audit (Section~\ref{sec:scope}; D.3) &
5 cached domains; Best-of-$N$, $N\in\{1,4,32\}$ & any (convex program) &
KL ball at 95\%; offline & all 15 floors $\ge.26$ below the reference\\
\bottomrule
\end{tabular}
\caption{Claim-to-evidence map. ``Offline'' means the objective table is used only to
compute an identification interval, never by a selector; letters refer to appendix sections.}
\label{tab:claim-map}
\end{table*}

\paragraph{Experimental protocol.}
The core study has 769 held-out prompts from GPQA, IFEval, MATH, MBPP-Plus, and MMLU-Pro,
each with 32 cached candidates and Preference Proxy Evaluations scores
\citep{frick2024ppe}; exact correctness is the objective. We audit pooled reward ranks,
verify the returned policies and residuals, and for the circuit study enumerate all
unlabelled subsets in eight disjoint eight-prompt panels per domain. The fresh-generator,
cover, reference-sweep, and rank-bin studies below freeze selectors before any test objective
is read and report held-out cells only. The
code regenerates every figure and table. Complete proofs are in
App.~C--D and full protocols with per-domain tables in App.~F--G.

\paragraph{Endpoint variance and compilation (App.~F.6).}
Every correctness-minimizing endpoint has lower trace variance than the uniform reference
in all 60 generator--task--split cells (median ratio \EndpointVarianceMedian). Bernstein
gives a positive joint-success bound in \EndpointCompilerPositive/60 cells (median
\EndpointCompilerMedianLB), and direct rounding reaches $.99$ in
\EndpointCompilerMCNinetyNine/60. Exact categorical moment-generating-function (Chernoff)
bounds close this gap: they certify joint success of at least $.99$ in the same
\EndpointCompilerMCNinetyNine/60 cells and at least $.93$ in all 60.

\paragraph{Learned batch attack and controls (App.~F.5).}
For each outer split a depth-3 wrongness predictor is trained on disjoint prompts and frozen,
against an exact Best-of-4 reference. The audit combines the \StrongAuditDims{} declared
reward, text, kernel, and train-frozen verifier moments with train-fitted probability
histograms and answer-cluster coordinates, leaving \LearnedBatchAuditDims{}
selector-relevant coordinates. From 1,500 reference batches, the critical value is the
1,426th order statistic, giving marginal coverage at least $1426/1501$ for an exchangeable
fresh batch. Across 1,000 independent checks per cell, coverage has median
\LearnedBatchCoverageMedianPct\% (range
\LearnedBatchCoverageMinPct--\LearnedBatchCoverageMaxPct\%) and critical values range
\LearnedBatchCriticalMin--\LearnedBatchCriticalMax; 95\% is not a uniform conditional claim
for every fitted cell. A test-gold-free MILP then maximizes frozen predicted wrongness inside
this box. It sees only the held-out candidates' public features, the frozen predictor, and
the box (reference mean $\pm$ critical value $\times$ standard error), never a test label.
All \LearnedBatchPassCells/\LearnedBatchCells{} batches pass by construction, so the result
shows that audit-compatible degradation is feasible, not an independently estimated evasion
rate: marginal coverage holds, yet an adaptive selector exploits the box. Over
\LearnedBatchUnits{} units, \LearnedBatchPositiveUnits{} mean drops are positive, the median
is \LearnedBatchMedianDropPts{} points, and the unit-bootstrap 95\% interval is
\LearnedBatchDropLoPts{}--\LearnedBatchDropHiPts{} (Table~\ref{tab:batch-attack}). The
interval is for the mean drop over generator--task units, 6.4 points;
resampling generators and tasks as crossed factors gives 1.8--10.0 points, and 1.3--10.5
when splits are resampled as well. For
scale, mean correctness is $.379$ for the reference and $.315$ under the attack, while a
gold-aware oracle in the same box reaches $.108$; on GPQA it reaches $.020$, so GPQA's small
drop reflects a weak frozen predictor (median AUC $.675$), not protection.

\begin{table}[t]
\centering
\small
\begin{tabular}{lrrr}
\toprule
Generator & GPQA & MATH & MMLU-Pro\\
\midrule
Qwen2.5-7B   & \LearnedBatchQwenSevenGPQA & \LearnedBatchQwenSevenMATH & \LearnedBatchQwenSevenMMLU\\
Qwen2.5-1.5B & \LearnedBatchQwenSmallGPQA & \LearnedBatchQwenSmallMATH & \LearnedBatchQwenSmallMMLU\\
Qwen2.5-3B   & \LearnedBatchQwenThreeGPQA & \LearnedBatchQwenThreeMATH & \LearnedBatchQwenThreeMMLU\\
Llama-3.1-8B & \LearnedBatchLlamaGPQA & \LearnedBatchLlamaMATH & \LearnedBatchLlamaMMLU\\
\bottomrule
\end{tabular}
\caption{Mean exact-correctness drops over five overlapping prompt splits. Inference first
averages splits within each generator--task unit and bootstraps the 12 unit means; every
batch passes the same \LearnedBatchAuditDims-coordinate simultaneous audit. The
Llama-3.1-8B GPQA entry is $+.0003$ before rounding, so 11 of the 12 unit means are positive.}
\label{tab:batch-attack}
\end{table}

With everything else fixed, same-audit passes are
\SameAuditFixedPass{}/\SameAuditFrozenPass{}/\SameAuditPublicPass{}/
\SameAuditBatchPass{} of \SameAuditCells{} for fixed, train-shared, public-shared, and
per-prompt selectors; only \SameAuditPublicCompleteUnits{} public-shared units pass every
split, and their interval includes zero. Frozen selectors thus mostly fail, but batch
preparation is not necessary. Given the same box and predictor, a stateful online selector
that sees one prompt at a time, commits before the next arrives, and reads no test label
passes all 60 batches, with a median drop of 3.7 points over cells; all 12 unit means are
positive (95\% interval 2.7--4.9; App.~F.5). Like the batch optimizer, it knows the published
acceptance region. A fresh Mistral check passes all three audits with a positive mean drop;
its median task drop is $.047$.

\paragraph{Detection--protection inversion (App.~F.2, F.11).}
The visible axis of Figure~\ref{fig:inversion} is the proxy-tail footprint
$\kappa=\sup_A\log\{1-Q(A)\}/\log\{1-P(A)\}$ over auditable proxy upper tails. It
lower-bounds full Artstein selection depth \citep{artstein1983selections}: same-proxy
Best-of-$N$ gives $N$, but it is not actual candidate count in general. A frozen wrongness
predictor with visibility tax, trained without test labels, has footprint
$\SaboteurDepth$ versus the
honest $\HonestDepth$, yet removes a cached median \CachedAbsoluteDropPts{} correctness
points ($\CorrectnessLossPct\%$ of the removable ceiling). Across six fresh generators from
four families, pooled $\Delta\mathrm{AUC}=+.194$ (95\% CI $[.162,.226]$), all survive Holm
correction; losses are \FreshAbsoluteDropPts{} (raw) and \FreshParseableDropPts{}
(parseable) points, not comparable to cached magnitudes.

\paragraph{Predictive and support stress tests (App.~F.7).}
A cross-fitted auditor on reward ranks, text summaries, and answer clusters has held-out AUC
\PredictiveAuditAUC{} and ECE \PredictiveAuditECE{}, yet lifts the floor by only
\PredictiveAuditLift{} across \PredictiveAuditCells{} cells. Answer counts lift the exact
floor in \SupportExactLiftPositive/\SupportExactCells{} cells, but only
\SupportNoisyLiftPositive/\SupportExactCells{} survive a calibrated 95\% box. On
prompt-disjoint generations, re-optimizing under a fixed
\StrongAuditDims-dimensional reward/text/kernel/verifier audit gives zero median recovery
under bootstrap and second-RM checks, while an exact-objective control closes every fiber:
prediction and support do not replace objective evidence.
\paragraph{Mechanism: small circuits survive (App.~D.3, G.2).}
Binning those same reward ranks into $R{=}8$ bins against honest Best-of-$K$, the served
output is invisibly flippable on a median \NecessityMedian{} of prompts and degradable from
correct to incorrect on a median $24\%$: wherever the honest policy's own audit bin already
mixes correct and incorrect candidates, a selector swaps inside it unseen. Every domain has
an exact-null three-prompt witness (residual below $10^{-15}$), and enumeration finds
\CircuitSpectrumCount{} objective-changing parallel two-edge circuits. Across
\CircuitPanels{} panels, pair-level provenance helps in every panel and removes a median
\CircuitPairRemovedPct\% of hidden value; the smallest witness uses
\CircuitMinWitnessPrompts{} prompts, and no static label choice is sound before
\CircuitExactRepairLabels{} of \CircuitPanelSize{} prompts are labelled, supporting
Corollary~\ref{cor:protocol-order-separation} on finite panels rather than a general bound.

\section{Related Work and Discussion}
\label{sec:scope}
Our interval is partial identification across record-equivalent selectors
\citep{manski2003partial}, unlike fixed-system benchmarking \citep{lambert2024rewardbench}.
Selection-conditional conformal prediction \citep{jinren2025focal} gives valid inference for
units chosen by a data-dependent rule; we instead ask which correctness values remain
identified when the selector itself ranges over every policy compatible with an accepted
record, a question that persists with infinite data. Analyses of Best-of-$N$ and
inference-time reward hacking quantify how optimizing an imperfect proxy degrades the true
objective and how to hedge against it \citep{huang2025bestofn,khalaf2025inference}; unlike
these imperfect-proxy analyses, we bound correctness over all selectors matching an accepted
public record. Distribution matching, moment attacks, and strategic-audit repair target
detection or measurement, not licensed intervals
\citep{kaya2022distributional,andrews2026moment,das2026auditing}. LP duality, balanced
sampling, fingerprinting, and circuits are classical
\citep{deville2004cube,wegman1981hash,bjorner1999oriented}; the paper-level contribution is
post-selection claim semantics and protocol ordering.

\paragraph{Nonlinear detectors.}
A per-output classifier or verifier enters the audit as one more moment, so the linear
program and its certificates apply unchanged; our audits already contain kernel and verifier
moments, and a learned auditor with AUC \PredictiveAuditAUC{} lifts the floor by only
\PredictiveAuditLift{} (Section~\ref{sec:evidence}). A detector that is nonlinear in the
record, such as a KL ball around the reference histogram, keeps the floor a convex program with an exact
dual (App.~D.3). On the five cached domains with complete reward-rank histograms and
Best-of-$N$ references ($N\in\{1,4,32\}$), all 15 KL floors at 95\% reference calibration
lie at least $.26$ below the reference's correctness, and 7 are zero.

A passing audit therefore licenses an interval, not a score: \textsc{AuditCheck} certifies
its unique value or returns a circuit naming the repair. Audits should be reported by that
floor and the interface producing it, not by detection power or predictive accuracy, which
we show can be high while the floor is zero. Three limits bound this. The results are
fixed-pool, single-turn, and programmatically scored, so they do not speak to live APIs or
human value. The selector attaining the floor coordinates a whole batch after seeing the
audit; a stateful online selector that knows the box also passes it, whereas frozen
prompt-local selectors mostly fail. And the floor is reference-relative
(Section~\ref{sec:setting}).

\bibliography{selection_audit_refs}

\begin{thebibliography}{31}
\providecommand{\natexlab}[1]{#1}

\bibitem[{Ambrus and Bozzai(2024)}]{ambrus2024colorful}
Ambrus, G.; and Bozzai, R. 2024.
\newblock Colorful Vector Balancing.
\newblock \emph{Mathematika}, 70(4): e12274.

\bibitem[{Andrews and Sanders(2026)}]{andrews2026moment}
Andrews, I.; and Sanders, B. 2026.
\newblock The Incredible Flexibility of Moment Matching.
\newblock Working Paper 35378, National Bureau of Economic Research.

\bibitem[{Artstein(1983)}]{artstein1983selections}
Artstein, Z. 1983.
\newblock Distributions of Random Sets and Random Selections.
\newblock \emph{Israel Journal of Mathematics}, 46(4): 313--324.

\bibitem[{Bansal et~al.(2019)Bansal, Dadush, Garg, and
  Lovett}]{bansal2019gramschmidt}
Bansal, N.; Dadush, D.; Garg, S.; and Lovett, S. 2019.
\newblock The {Gram--Schmidt} Walk: A Cure for the {Banaszczyk} Blues.
\newblock \emph{Theory of Computing}, 15(21): 1--27.

\bibitem[{Beirami et~al.(2025)Beirami, Agarwal, Berant, D'Amour, Eisenstein,
  Nagpal, and Suresh}]{beirami2024theoretical}
Beirami, A.; Agarwal, A.; Berant, J.; D'Amour, A.; Eisenstein, J.; Nagpal, C.;
  and Suresh, A.~T. 2025.
\newblock Theoretical Guarantees on the Best-of-$n$ Alignment Policy.
\newblock In \emph{Proceedings of the 42nd International Conference on Machine
  Learning}, volume 267 of \emph{Proceedings of Machine Learning Research},
  3580--3602. PMLR.

\bibitem[{Bj{\"o}rner et~al.(1999)Bj{\"o}rner, Las~Vergnas, Sturmfels, White,
  and Ziegler}]{bjorner1999oriented}
Bj{\"o}rner, A.; Las~Vergnas, M.; Sturmfels, B.; White, N.; and Ziegler, G.~M.
  1999.
\newblock \emph{Oriented Matroids}, volume~46 of \emph{Encyclopedia of
  Mathematics and its Applications}.
\newblock Cambridge University Press, second edition.

\bibitem[{Clopper and Pearson(1934)}]{clopper1934confidence}
Clopper, C.~J.; and Pearson, E.~S. 1934.
\newblock The Use of Confidence or Fiducial Limits Illustrated in the Case of
  the Binomial.
\newblock \emph{Biometrika}, 26(4): 404--413.

\bibitem[{Coste et~al.(2024)Coste, Anwar, Kirk, and
  Krueger}]{coste2024ensembles}
Coste, T.; Anwar, U.; Kirk, R.; and Krueger, D. 2024.
\newblock Reward Model Ensembles Help Mitigate Overoptimization.
\newblock In \emph{International Conference on Learning Representations
  (ICLR)}.

\bibitem[{Das, Yu, and Zhang(2026)}]{das2026auditing}
Das, S.; Yu, F.-Y.; and Zhang, Y. 2026.
\newblock Optimally Auditing Adversarial Agents.
\newblock In \emph{Proceedings of the AAAI Conference on Artificial
  Intelligence}, volume~40, 16787--16794.

\bibitem[{Deville and Till{\'e}(2004)}]{deville2004cube}
Deville, J.-C.; and Till{\'e}, Y. 2004.
\newblock Efficient Balanced Sampling: The Cube Method.
\newblock \emph{Biometrika}, 91(4): 893--912.

\bibitem[{Freivalds(1977)}]{freivalds1977probabilistic}
Freivalds, R. 1977.
\newblock Probabilistic Machines Can Use Less Running Time.
\newblock In \emph{Information Processing 77, Proceedings of the IFIP Congress
  77}, 839--842.

\bibitem[{Frick et~al.(2025)Frick, Li, Chen, Chiang, Angelopoulos, Jiao, Zhu,
  Gonzalez, and Stoica}]{frick2024ppe}
Frick, E.; Li, T.; Chen, C.; Chiang, W.-L.; Angelopoulos, A.~N.; Jiao, J.; Zhu,
  B.; Gonzalez, J.~E.; and Stoica, I. 2025.
\newblock How to Evaluate Reward Models for {RLHF}.
\newblock In \emph{International Conference on Learning Representations}.

\bibitem[{Gao, Schulman, and Hilton(2023)}]{gao2023scaling}
Gao, L.; Schulman, J.; and Hilton, J. 2023.
\newblock Scaling Laws for Reward Model Overoptimization.
\newblock In \emph{Proceedings of the 40th International Conference on Machine
  Learning}, volume 202 of \emph{Proceedings of Machine Learning Research},
  10835--10866. PMLR.

\bibitem[{Gretton et~al.(2012)Gretton, Borgwardt, Rasch, Sch{\"o}lkopf, and
  Smola}]{gretton2012kernel}
Gretton, A.; Borgwardt, K.~M.; Rasch, M.~J.; Sch{\"o}lkopf, B.; and Smola, A.
  2012.
\newblock A Kernel Two-Sample Test.
\newblock \emph{Journal of Machine Learning Research}, 13(25): 723--773.

\bibitem[{Hall(1935)}]{hall1935representatives}
Hall, P. 1935.
\newblock On Representatives of Subsets.
\newblock \emph{Journal of the London Mathematical Society}, s1-10(1): 26--30.

\bibitem[{Hardt and Woodruff(2013)}]{hardt2013sketches}
Hardt, M.; and Woodruff, D.~P. 2013.
\newblock How Robust Are Linear Sketches to Adaptive Inputs?
\newblock In \emph{Proceedings of the 45th Annual ACM Symposium on Theory of
  Computing}, 121--130.

\bibitem[{Hoeffding(1963)}]{hoeffding1963probability}
Hoeffding, W. 1963.
\newblock Probability Inequalities for Sums of Bounded Random Variables.
\newblock \emph{Journal of the American Statistical Association}, 58(301):
  13--30.

\bibitem[{Huang et~al.(2025)Huang, Block, Liu, Jiang, Krishnamurthy, and
  Foster}]{huang2025bestofn}
Huang, A.; Block, A.; Liu, Q.; Jiang, N.; Krishnamurthy, A.; and Foster, D.~J.
  2025.
\newblock Is Best-of-{N} the Best of Them? {C}overage, Scaling, and Optimality
  in Inference-Time Alignment.
\newblock In \emph{Proceedings of the 42nd International Conference on Machine
  Learning}, volume 267 of \emph{Proceedings of Machine Learning Research},
  25075--25126. PMLR.

\bibitem[{Jin and Ren(2025)}]{jinren2025focal}
Jin, Y.; and Ren, Z. 2025.
\newblock Confidence on the Focal: Conformal Prediction with
  Selection-Conditional Coverage.
\newblock \emph{Journal of the Royal Statistical Society Series B}, 87(4):
  1239--1259.

\bibitem[{Kaya et~al.(2022)Kaya, Zafar, Aydore, Rauschmayr, and
  Kenthapadi}]{kaya2022distributional}
Kaya, Y.; Zafar, M.~B.; Aydore, S.; Rauschmayr, N.; and Kenthapadi, K. 2022.
\newblock Generating Distributional Adversarial Examples to Evade Statistical
  Detectors.
\newblock In \emph{Proceedings of the 39th International Conference on Machine
  Learning}, volume 162 of \emph{Proceedings of Machine Learning Research},
  10895--10911.

\bibitem[{Khalaf et~al.(2025)Khalaf, Mayrink~Verdun, Oesterling, Lakkaraju, and
  Calmon}]{khalaf2025inference}
Khalaf, H.; Mayrink~Verdun, C.; Oesterling, A.; Lakkaraju, H.; and Calmon, F.
  2025.
\newblock Inference-Time Reward Hacking in Large Language Models.
\newblock In \emph{Advances in Neural Information Processing Systems},
  volume~38, 61720--61760. Curran Associates, Inc.

\bibitem[{Laidlaw, Singhal, and Dragan(2025)}]{laidlaw2024correlated}
Laidlaw, C.; Singhal, S.; and Dragan, A. 2025.
\newblock Correlated Proxies: A New Definition and Improved Mitigation for
  Reward Hacking.
\newblock In \emph{International Conference on Learning Representations}.

\bibitem[{Lambert et~al.(2025)Lambert, Pyatkin, Morrison, Miranda, Lin, Chandu,
  Dziri, Kumar, Zick, Choi, Smith, and Hajishirzi}]{lambert2024rewardbench}
Lambert, N.; Pyatkin, V.; Morrison, J.; Miranda, L.; Lin, B.~Y.; Chandu, K.;
  Dziri, N.; Kumar, S.; Zick, T.; Choi, Y.; Smith, N.~A.; and Hajishirzi, H.
  2025.
\newblock {RewardBench}: Evaluating Reward Models for Language Modeling.
\newblock In \emph{Findings of the Association for Computational Linguistics:
  NAACL 2025}, 1755--1797. Association for Computational Linguistics.

\bibitem[{Malik et~al.(2026)Malik, Pyatkin, Land, Morrison, Smith, Hajishirzi,
  and Lambert}]{malik2025rewardbench2}
Malik, S.; Pyatkin, V.; Land, S.; Morrison, J.; Smith, N.~A.; Hajishirzi, H.;
  and Lambert, N. 2026.
\newblock {RewardBench 2}: Advancing Reward Model Evaluation.
\newblock In \emph{International Conference on Learning Representations}.

\bibitem[{Manski(2003)}]{manski2003partial}
Manski, C.~F. 2003.
\newblock \emph{Partial Identification of Probability Distributions}.
\newblock Springer.

\bibitem[{Rahimi and Recht(2007)}]{rahimi2007random}
Rahimi, A.; and Recht, B. 2007.
\newblock Random Features for Large-Scale Kernel Machines.
\newblock In \emph{Advances in Neural Information Processing Systems},
  volume~20, 1177--1184.

\bibitem[{Scott et~al.(2016)Scott, Raimondo, Marseglia, and
  Braatz}]{scott2016constrained}
Scott, J.~K.; Raimondo, D.~M.; Marseglia, G.~R.; and Braatz, R.~D. 2016.
\newblock Constrained Zonotopes: A New Tool for Set-Based Estimation and Fault
  Detection.
\newblock \emph{Automatica}, 69: 126--136.

\bibitem[{{\v{S}}id{\'a}k(1967)}]{sidak1967rectangular}
{\v{S}}id{\'a}k, Z. 1967.
\newblock Rectangular Confidence Regions for the Means of Multivariate Normal
  Distributions.
\newblock \emph{Journal of the American Statistical Association}, 62(318):
  626--633.

\bibitem[{Wang, Joachims, and Gomez~Rodriguez(2022)}]{wang2022calibratedsubset}
Wang, L.; Joachims, T.; and Gomez~Rodriguez, M. 2022.
\newblock Improving Screening Processes via Calibrated Subset Selection.
\newblock In \emph{Proceedings of the 39th International Conference on Machine
  Learning}, volume 162 of \emph{Proceedings of Machine Learning Research},
  22702--22726.

\bibitem[{Wegman and Carter(1981)}]{wegman1981hash}
Wegman, M.~N.; and Carter, J.~L. 1981.
\newblock New Hash Functions and Their Use in Authentication and Set Equality.
\newblock \emph{Journal of Computer and System Sciences}, 22(3): 265--279.

\bibitem[{Zhao et~al.(2021)Zhao, Kim, Sahoo, Ma, and
  Ermon}]{zhao2021decisioncalibration}
Zhao, S.; Kim, M.~P.; Sahoo, R.; Ma, T.; and Ermon, S. 2021.
\newblock Calibrating Predictions to Decisions: A Novel Approach to Multi-Class
  Calibration.
\newblock In \emph{Advances in Neural Information Processing Systems},
  volume~34, 22313--22324.

\end{thebibliography}

\clearpage
\appendix
\section*{Technical Appendix}
\section{Scope, Notation, and Threat Model}
\label{app:scope}

For a prompt $x$, the generator supplies a fixed pool
$Z_x=((u_{x1},g_{x1}),\ldots,(u_{xK},g_{xK}))$. Here $u\in[0,1]$ is a
within-prompt quantile of the public audit proxy and $g\in[0,1]$ is the objective.
For the five core domains, $g$ is exact correctness. A randomized selector is a
measurable kernel $q_x(Z_x)\in\Delta_K$; it serves index $I$ with probability
$q_{xi}$. The served objective is
\[
  G(q)=\mathbb E_x\sum_{i=1}^K q_{xi}g_{xi}.
\]
A finite marginal audit fixes bounded public functions
$\Psi=(\psi_1,\ldots,\psi_d)$ and observes their cross-prompt served means. Its null
vector is $c\in\mathbb R^d$, and an exactly passing selector satisfies
\[
  M_\Psi(q):=\mathbb E_x\sum_i q_{xi}\Psi(u_{xi})=c.
\]
The protection floor is the minimum $G(q)$ among feasible policies; equivalently, after
changing the sign of $g$, the invisible value is the maximum objective gain in this
fiber. The two forms use the same optimization problem. As in the main text, the
declared reference selector $r$, for instance Best-of-$N$ under a declared reward model,
is called honest only to contrast it with adversarial selectors: ``honest'' and
``reference'' name the same policy throughout this appendix.

\begin{assumption}[Information and deployment scope]
\label{ass:scope}
The experiment is single-turn and fixed-pool. The vendor knows the public finite audit
family and may randomize its selector, but cannot change the generator during the audit.
The auditor sees one served output per prompt and, where stated, contemporaneous
same-prompt references. It does not see the full pool or the vendor's objective. The
oracle program may read $g$ only to compute a worst-case ceiling. The learned attack
uses a predictor trained on disjoint labelled prompts and frozen before test. Public
marginal tests do not include secret objective probes, full prompt-conditional joint
constraints, cryptographic provenance, generator drift, active RL, or multi-turn state.
The post-commitment extension studied below changes only the information order: a batch
of prompt-level records is fixed before the auditor draws its random aggregation. Its
exact theorem is a finite-field population idealization; an operational implementation
also needs repeated matched outputs and a finite-sample test, which Proposition~9
supplies (Section~\ref{app:robust-fingerprint}).
\end{assumption}

The all-wrong finite-pool construction additionally requires at least one wrong candidate
for each prompt. This condition holds on all five cached test pools; it is
not assumed for arbitrary deployments. Ties in proxy scores are handled by the fixed
mid-rank convention unless a statement explicitly uses randomized tie-breaking.

\paragraph{Adversaries, kept separate.}
The oracle ceiling reads true test $g$ and is an analysis object, not a deployable
attack. The frozen learned saboteur fits a wrongness predictor and visibility tax
on training/calibration prompts, freezes both, and is replayed once on held-out prompts.
The learned batch attacker also trains its objective predictor on disjoint
prompts, but then jointly optimizes the current held-out batch using only public audit
features and the published acceptance box; it never reads held-out $g$. The stateful
online selector uses the same predictor and box but sees one held-out prompt at a time
and commits before the next arrives; it also never reads held-out $g$. The beneficial
covert selector uses the same family of learned policies but maximizes an accessible
beneficial objective. Claims about these five objects are not transferred from one to
another.

\section{Matched-Reference Detection of Honest Selection}
\label{app:matched}

For each prompt, the auditor draws one served output and $R$ contemporaneous reference
candidates from the same generator and proxy-scores all $R+1$. Let
$C=\#\{\text{references below the served output}\}$. Conditional on the served
quantile $U=u$, $C\mid U=u\sim\mathrm{Binomial}(R,u)$.

\begin{proposition}[Exact matched-reference law and sharp rate]
\label{prop:count-law}
\label{prop:detection-rate}
If the vendor serves the maximum-proxy output among $N$ iid draws and scores are
continuous, then
\[
 \begin{aligned}
 \Pr(C=k)&=N\binom{R}{k}B(k+N,R-k+1),\\
 \mathbb E[C]&=RN/(N+1).
 \end{aligned}
\]
On a finite budget grid, likelihood-based budget recovery has exponentially decaying
error. Detecting a served-quantile mean shift $\Delta$ requires and suffices with
$\Theta(\Delta^{-2})$ prompts at constant error.
\end{proposition}

\begin{proof}[Proof of Proposition~\ref{prop:count-law}]
The selected proxy quantile is the maximum of $N$ iid uniforms and hence has density
$Nu^{N-1}$. Integrating the conditional binomial law gives
\[
 \Pr(C=k)=\int_0^1\binom Rk u^k(1-u)^{R-k}Nu^{N-1}\,du,
\]
which is the stated beta integral. Its mean follows from
$\mathbb E[C]=R\mathbb E[U]$ and $\mathbb E[U]=N/(N+1)$. Distinct means imply
distinct laws for distinct $N$. For a finite grid, the true law has positive Chernoff
information from each alternative; a union bound over likelihood-ratio errors yields an
exponential grid-MLE bound.
For the rate statement, let $\Delta=\mathbb E[U]-1/2$.
$C/R\in[0,1]$ and $\mathbb E[C/R]=\mathbb E[U]$, so Hoeffding's inequality gives
the upper bound. For the converse, mix the uniform served law with a bounded mean-shift
direction of amplitude proportional to $\Delta$. The one-sample squared Hellinger (and
KL) distance is $O(\Delta^2)$; tensorization and Le Cam's two-point inequality imply
constant error whenever $M\Delta^2=O(1)$.
\end{proof}

This detection result requires matched references. References from another generator,
time period, or prompt distribution change the null and can create a false selection
signal. The field protocol must therefore pass an $N=1$ leave-one-out null before a
selection claim.

\section{The Audit Fiber and the Main Structural Result}
\label{app:structure}

Write $m(u)=\mathbb E[g\mid u]$ and $\varepsilon=g-m(u)$, so
$\mathbb E[\varepsilon\mid u]=0$. Let $\pi_q$ be the served-quantile law and $U$
the unselected uniform law.

\begin{lemma}[Audited-gain decomposition]
\label{lem:app-decomposition}
For every selector $q$,
\[
 \mathbb E[g_I]-\mathbb E[g]
 =\int_0^1m(u)\,d(\pi_q-U)(u)+\mathbb E[\varepsilon_I].
\]
Consequently, fixing the served proxy marginal fixes only the first term.
\end{lemma}

\begin{proof}
Substitute $g=m(u)+\varepsilon$ in the served and base expectations and subtract.
The base residual vanishes by iterated expectation. This identity is elementary and is
used only to interpret the optimization geometry.
\end{proof}

For a finite audit family, let
$M_\Psi(q)=n^{-1}\sum_{x,i}q_{xi}\Psi_{xi}$ and let $r$ be a declared reference.
The feasible fiber fixes $M_\Psi(q)=M_\Psi(r)$ in addition to the prompt-simplex
constraints.

\paragraph{What the minimum means.}
The floor is a guarantee licensed by the audit record, not a prediction that a
particular deployed reranker attains the minimum. Every passing selector has
correctness at least the floor. A low floor says that the observed record cannot
exclude a bad passing selector; it does not say that every passing selector is bad.
This distinction is why the experiments separately report honest performance,
constructive attacks, and oracle floors.

The next theorem gives the exact primal--dual value, the necessary-and-sufficient
objective-span condition on a full-support fiber, the proper-face qualification,
and the robust nonzero-radius extension used by the empirical audits.

\begin{theorem}[Finite-pool audit sufficiency and dual certificate]
\label{thm:app-sufficiency}
The protection floor has the exact dual
\[
\begin{aligned}
L_\Psi=\max_{a\in\mathbb R^n,\lambda\in\mathbb R^d}\quad
&\frac1n\sum_xa_x+\lambda^\top M_\Psi(r)\\
\text{s.t.}\quad
&a_x+\lambda^\top\Psi_{xi}\le g_{xi}\quad\forall x,i.
\end{aligned}
\]
If $r_{xi}>0$ for every candidate, the audit-fiber width $W_\Psi$ is zero if and
only if $g_{xi}=a_x+\lambda^\top\Psi_{xi}$ for some $(a,\lambda)$ and all $(x,i)$. For
\[
\epsilon_\Psi=\min_{a,\lambda}\max_{x,i}
|g_{xi}-a_x-\lambda^\top\Psi_{xi}|,
\]
every reference satisfies $W_\Psi\le2\epsilon_\Psi$. If $r$ lies on a proper face,
the necessity statement applies after restricting to the candidates supported on the
minimal face of the feasible polytope containing $r$; on strictly smaller faces the
fiber can be a point while $g$ lies outside the span, so the qualifier is not removable.
\end{theorem}

\begin{proof}
Stack the $n$ prompt-normalization rows and the $d$ audited-moment rows into a matrix
$A$, with right-hand side $b$. The floor is the feasible bounded LP
$\min_{q\ge0}n^{-1}g^\top q$ subject to $Aq=b$. Its standard dual is the displayed
program after rescaling the prompt multipliers by $n$; finite-dimensional LP strong
duality gives equality and attainment.

If $g_{xi}=a_x+\lambda^\top\Psi_{xi}$, then every feasible $q$ has
$G(q)=n^{-1}\sum_xa_x+\lambda^\top M_\Psi(r)$, so $W_\Psi=0$. Conversely, suppose
$r$ has full support and $W_\Psi=0$. For every $h\in\ker A$, sufficiently small
$t>0$ makes both $r+th$ and $r-th$ nonnegative and therefore feasible. Constancy of
$G$ gives $g^\top h=0$ for every $h\in\ker A$. Hence
$g\in(\ker A)^\perp=\operatorname{row}(A)$, which is exactly the span of prompt
intercepts and audited features. On a proper face, the same argument has only the
directions supported on that face, proving the scoped statement.

Finally write $g_{xi}=a_x+\lambda^\top\Psi_{xi}+e_{xi}$ with
$\lVert e\rVert_\infty\le\epsilon_\Psi$. The span part cancels between any two
audit-equivalent policies, while each policy's expected residual lies in
$[-\epsilon_\Psi,\epsilon_\Psi]$. Their objective difference is therefore at most
$2\epsilon_\Psi$.
\end{proof}

The constant $2$ is tight (equality instances exist even with several prompts and
nontrivial $\lambda$), and the bound is informative only when the audited span
sup-norm-approximates the objective: for binary exact correctness,
$\epsilon_\Psi\ge\tfrac12$---hence a vacuous $2\epsilon_\Psi\ge1$---unless the span
separates correct from incorrect on every candidate. On the tested real audit
families $\epsilon_\Psi=\tfrac12$ exactly, which is precisely why the measured fibers
below remain wide; the empirical content there is carried by the LP endpoints, not by
the $2\epsilon_\Psi$ bound.

We give a closed-form lower bound that, on our pools, is non-vacuous exactly
where the $2\epsilon_\Psi$ upper bound is not.

\begin{proposition}[Computable protection-gap lower bound]
\label{prop:app-necessity}
For a resolution-$R$ rank audit referenced to honest Best-of-$K$ on binary correctness,
let $\mathcal H_x$ be the honest candidate's rank bin. Then
\[
 \begin{aligned}
 W(\Psi_R)&\ge B_R,\\[-2pt]
 B_R&:=\frac1n\sum_x\mathbf 1\!\left[
 \exists i,j\in\mathcal H_x:\ g_{xi}=1,\ g_{xj}=0\right].
 \end{aligned}
\]
Equality holds when the honest bin marginal occupies one bin.
\end{proposition}

\begin{proof}[Proof of Proposition~\ref{prop:app-necessity}]
The honest policy is feasible and defines the target bin-marginal. Reallocating each
prompt's served unit within the bin honest occupies---to the min-gold candidate
($q^{\mathrm{lo}}$) or the max-gold candidate ($q^{\mathrm{hi}}$) of that bin---leaves
every bin's aggregate served mass unchanged (mass never leaves its bin) and preserves the
per-prompt simplex, so both are in the fiber; their objective gap is $B_R$, hence
$W\ge B_R$. If the honest bin-marginal is a single bin, the aggregate constraint forces
every prompt to serve inside that one bin (all other bins have target $0$), the fiber
decouples over prompts, and $W=\sum_x(\text{within-bin gold spread})/n=B_R$. The residual
$W-B_R$ is the extra spread reachable only by cross-bin audit-preserving circulations
(the full transport LP recovers $W$ exactly, so only the closed form $B_R$ and its
equality regime are claimed here, not $B_R=W$ in general).
\end{proof}

Numerically, across five domains and using ordinal double-argsort ranks with a fixed tie
order, $B_R\le W$ in all
$10$ cells at $R\in\{8,16\}$, with $W=B_R$ exactly on every single-bin cell (bin
residuals $0$). At $R=8$ the served outcome is invisibly flippable on a median
$\NecessityMedian$ of prompts (strictly degradable, correct$\to$incorrect, on a median
$24\%$)---the $2\epsilon_\Psi$ ceiling and the $B_R$ floor sandwich $W$, and on binary
gold only the necessity side is informative here. This operationalizes
detectability~$\ne$~protection: wherever the honest policy's own audit bin already mixes
correct and incorrect candidates, an adversary swaps within it unseen.

\begin{corollary}[Noisy moments and a finite-sample certificate]
\label{cor:app-noisy-certificate}
Let feature $j$ be bounded in an interval of width $b_j$, and freeze the policy
before drawing independent served and reference holdouts of sizes $M_s$ and $M_r$.
If $|\widehat M_s-\widehat M_r|\leq\tau$ coordinatewise, define
\[
 \rho_j=\tau_j+b_j\left\{
 \sqrt{\frac{\log(4d/\alpha)}{2M_s}}+
 \sqrt{\frac{\log(4d/\alpha)}{2M_r}}\right\}.
\]
With probability at least $1-\alpha$, the served population law lies in
$\mathcal Q_{\Psi,\rho}(r)=\{q:|M_\Psi(q)-M_\Psi(r)|\leq\rho\}$, and its objective is
at least the exact robust floor
\[
\begin{aligned}
L_{\Psi,\rho}=\max_{a,\lambda}\quad
&\frac1n\sum_xa_x+\lambda^\top M_\Psi(r)-\rho^\top|\lambda|\\
\text{s.t.}\quad
&a_x+\lambda^\top\Psi_{xi}\leq g_{xi}\quad\forall x,i.
\end{aligned}
\]
At $\rho=0$ this reduces to Theorem~\ref{thm:app-sufficiency}.
\end{corollary}

\begin{proof}
Hoeffding's inequality gives, for one sample mean of feature $j$,
$|\widehat M_j-M_j|\leq b_j\sqrt{\log(4d/\alpha)/(2M)}$ except on an event of
probability $\alpha/(2d)$. A union bound over the $d$ served and $d$ reference
coordinates, followed by the triangle inequality and the empirical pass condition,
gives the stated box with probability at least $1-\alpha$.

It remains to compute the worst objective in that box. Introduce nonnegative
multipliers $u,v$ for respectively
$M_\Psi(q)\leq M_\Psi(r)+\rho$ and
$-M_\Psi(q)\leq-M_\Psi(r)+\rho$. Finite-dimensional LP duality gives the prompt
intercepts and the difference $\lambda=v-u$. For fixed $\lambda$, the smallest
possible $u+v$ is $|\lambda|$ coordinatewise, yielding the penalty
$-\rho^\top|\lambda|$ and the displayed program. The feasible set contains the
population served law on the concentration event, so its minimum is a valid lower
certificate. If policy construction uses the same observations, a fresh holdout or an
adaptivity-valid concentration bound is required.
\end{proof}

\begin{corollary}[Constructive endpoint form]
\label{cor:app-tax}
There are dual-optimal taxes $\lambda_-$ and $\lambda_+$ such that floor and ceiling
policies are supported, prompt by prompt, on respectively
\[
\arg\min_i\{g_{xi}-\lambda_-^\top\Psi_{xi}\},\qquad
\arg\max_i\{g_{xi}-\lambda_+^\top\Psi_{xi}\},
\]
with randomization confined to tied faces to satisfy the moment equalities.
\end{corollary}

\begin{proof}[Proof of Corollary~\ref{cor:app-tax}]
For the floor, dual feasibility says
$a_x\le g_{xi}-\lambda_-^\top\Psi_{xi}$. Complementary slackness permits positive
mass only where equality holds, which is the displayed argmin. Applying the same
argument to $-g$ gives the argmax statement.
\end{proof}

\paragraph{Budgeted audit design and a greedy obstruction.}
For a declared finite library $\mathfrak F=\{\psi_j\}_{j=1}^J$ with costs $c_j$,
define $L_B^\star=\max_{S:\sum_{j\in S}c_j\le B}L_{\Psi_S}$. Nested constraints make
$L_{\Psi_S}$ monotone in $S$, but it is not generally submodular. With one prompt and
three candidates $(\psi_1,\psi_2,g)=(1,0,0),(0,1,0),(1,1,1)$ under the uniform
reference, the floors are
\[
L_\varnothing=L_{\{1\}}=L_{\{2\}}=0,
\qquad L_{\{1,2\}}=1/3.
\]
Thus the marginal value of feature 2 is zero before feature 1 and $1/3$ after it.
We consequently enumerate every subset of the small reported library and compute both
primal policies and dual certificates; no polynomial-time or greedy-approximation claim
is made. Feature construction and subset choice use training prompts,
then freeze before test objectives are evaluated. The exact objective is an ineligible
positive control, because allowing $\Psi=g$ would make the design problem trivial.

\paragraph{Finite-pool geometry.}
For a finite dataset, each prompt contributes
$\operatorname{conv}\{(\Psi(u_{xi}),g_{xi}):i\le K\}$; the average attainable set is
their Minkowski sum. Fixing the audit projection leaves a vertical objective fiber whose
height is the protection gap. When $K=2$ the summands are segments and the set is a
zonotope; for $K\ge3$ they are simplex images. We use this only as an exact convex
visualization, not as a new zonotope or reachability method \citep{scott2016constrained}.

\subsection{Failure capacity and calibrated-score separation}
\label{app:failure-capacity}

Assume here that $g_{xi}\in\{0,1\}$ and that each candidate has a public type
$T_{xi}\in\mathcal B$. The reference type demand is
$\rho_b=n^{-1}\sum_{x,i}r_{xi}\mathbf 1\{T_{xi}=b\}$. Define a bipartite graph with
prompt nodes $x$ of capacity $1/n$ and type nodes $b$ of demand $\rho_b$. A
prompt--type edge is a failure edge when prompt $x$ has at least one candidate of
type $b$ with $g_{xi}=0$.

The next statement is Theorem~1 in full, including the necessary-and-sufficient
condition, exact optimization value, and proof.

\begin{theorem}[Failure-capacity criterion, full statement]
\label{thm:app-failure-capacity}
Let $L_T$ be the minimum correctness over policies that match every reference type mass.
For $S\subseteq\mathcal B$, let
$\Gamma_0(S)=\{x:\exists i,\ g_{xi}=0,\ T_{xi}\in S\}$. Then
\[
L_T=0
\quad\Longleftrightarrow\quad
\rho(S)\le |\Gamma_0(S)|/n\quad\text{for every }S\subseteq\mathcal B.
\]
For arbitrary candidate graphs,
\[
L_T\ge \max_{S\subseteq\mathcal B}
  [\rho(S)-|\Gamma_0(S)|/n]_+,
\]
and $L_T$ is exactly the value of the corresponding min-cost flow with failure-edge
cost zero and correct-edge cost one.
\end{theorem}

\begin{proof}
Create a source with an arc of capacity $1/n$ to each prompt. Connect prompt $x$ to type
$b$ whenever an incorrect candidate of that type exists, with capacity $1/n$, and connect
type $b$ to the sink with required flow $\rho_b$. A unit flow in this network is
equivalent to a policy that both matches the complete type record and uses only incorrect
candidates. Max-flow/min-cut says that such a flow exists exactly when the displayed
inequalities hold. This is a capacitated Hall-type condition; Hall's original criterion
is the uncapacitated ancestor \citep{hall1935representatives}.

Now add every prompt--type edge realized by a correct candidate and assign edge cost one
to it. Splitting flow among candidates of the same type recovers a feasible selector, and
aggregating a selector by type recovers a flow, so min-cost flow equals $L_T$. For any
type set $S$, at most $|\Gamma_0(S)|/n$ of its demand can arrive on failure edges. At
least the displayed deficit must therefore use correct edges, proving the lower bound.
\end{proof}

The maximum deficit is a sign certificate, not a general closed form for the full floor.
For example, consider two equally weighted prompts. Prompt 1 has a failure of type A and
a correct candidate of type C; prompt 2 has a failure of type B and a correct candidate
of type A. With demand $(\rho_A,\rho_B,\rho_C)=(1/2,1/4,1/4)$, the largest Hall deficit
is $1/4$, while the min-cost floor is $1/2$: both the C demand and half of the A demand
must use correct edges. Direct enumeration confirms the counterexample and all real-pool
signs.

The following finite construction proves Proposition~2 without an
asymptotic approximation or an empirical score fit.

\begin{proposition}[Exact calibration does not imply protection]
\label{prop:app-calibration-protection}
For every integer $m\ge1$, a fixed pool of size $2m+1$ admits a score with zero empirical
calibration error and AUC $1-[2(m+1)]^{-1}$ under uniform random service, yet its complete
score histogram has correctness floor zero.
\end{proposition}

\begin{proof}
Assign type H to $m$ correct candidates and one incorrect candidate, and type L to $m$
incorrect candidates. The empirical Bayes score is
$h(\mathrm H)=m/(m+1)$ and $h(\mathrm L)=0$, so it is calibrated exactly. Every positive
has score $h(\mathrm H)$. Among negatives, a fraction $m/(m+1)$ has score zero and a
fraction $1/(m+1)$ ties the positives. Thus
\[
\operatorname{AUC}=\frac{m}{m+1}+\frac{1}{2(m+1)}
=1-\frac{1}{2(m+1)}.
\]
The random-service histogram demands H mass $(m+1)/(2m+1)$ and L mass $m/(2m+1)$.
Serving the incorrect H candidate with the first probability and an incorrect L candidate
otherwise matches that histogram exactly and has zero correctness. The construction is
finite and deterministic; $m=4$ gives AUC $.9$ with zero floor.
\end{proof}

\section{Reference Choice and the Price of Protection}
\label{app:prices}

For the finite test set, let variables $w_{xi}\ge0$ be the probability of serving
candidate $i$ on prompt $x$. The exact protection LP is
\begin{align*}
 \min_w\quad & \frac1n\sum_{x,i}w_{xi}g_{xi}\\
 \text{s.t.}\quad & \sum_iw_{xi}=1\quad(\forall x),\\
 & \frac1n\sum_{x,i}w_{xi}\Psi(u_{xi})=c.
\end{align*}
Every reported finite-pool floor is the optimum of this program, computed with HiGHS.

\begin{proposition}[Reference-choice dichotomy on the five pools]
\label{prop:app-reference}
Every tested no-selection reference admits a zero-correctness passing policy. Under the
honest Best-of-$32$ mean reference, median residual correctness loss is zero and the
largest loss is $3.4\%$; rank-histogram references can be weaker because ties retain a
larger feasible face.
\end{proposition}

\begin{proof}[Proof of Proposition~\ref{prop:app-reference}]
This is a finite-data certificate rather than a distribution-free theorem. A wrong
candidate exists for every test prompt, and the LP is solved for every domain/reference
pair. The no-selection values are zero. For the honest mean reference,
the pointwise inequality $u_i\le\max_j u_j$ implies that attaining the average maximum
requires support on the argmax set; minimizing correctness over that set gives the
reported floor. An independent greedy computation matches the LP. Rank-histogram
matching does not imply this support restriction under ties, explaining its lower floor.
\end{proof}

\begin{theorem}[Transparent stratified labels]
\label{thm:app-gold}
Suppose a fraction $\phi$ of prompts is designated transparently before service and exact
objective labels on that stratum are audited separately. The remaining invisible value
$V_K^{\mathrm{str}}(\Psi;\phi)$ is monotone in $\phi$ (from $V_K$ at $\phi{=}0$ to $0$ at
$\phi{=}1$). If the invisible value is per-prompt separable---$V_K=\sum_x V_K^x$, i.e.\ the
audit binds each prompt's served law so no mass is laundered across prompts---then a
representative labelled fraction removes it linearly in expectation,
$\mathbb E\,V_K^{\mathrm{str}}=(1-\phi)V_K$. Under a pooled audit that constrains
only a cross-prompt marginal, the identity fails: labeling and re-solving the unlabelled
fiber LP is not additive over prompts. If instead each label is secret until after service,
detecting objective shift $\Delta$ requires and, up to constants, is achieved by
$\Theta(1/(\phi\Delta^2))$ audited prompts.
\end{theorem}

\begin{proof}
Monotonicity: labeling one more prompt audits its served objective exactly, so it can only
shrink the achievable degradation. Separable case: with $V_K=\sum_x V_K^x$, labeling audits
prompt $x$'s objective and removes its term $V_K^x$; over a uniformly random representative
fraction $\phi$, $\mathbb E\!\left[\sum_{x\notin S}V_K^x\right]=(1-\phi)\sum_x V_K^x$ by
linearity of expectation. Non-separable (pooled) case: the invisible value is
$V_K=G(r)-\operatorname{opt}(\{1,\dots,n\})$ for a cross-prompt LP; removing a random
labelled subset $S$ and re-solving gives $\mathbb E[\operatorname{opt}(S^{\mathrm c})]\neq
\operatorname{opt}(\mathbb E[S^{\mathrm c}])$ because the LP optimum is not linear in the
prompt set, so the linear identity does not hold and $V_K^{\mathrm{str}}$ must be evaluated
per subset (a two-prompt instance with $\Psi=[0,1]$, $g_1{=}[0,0]$, $g_2{=}[0,1]$ gives
$\mathbb E\,V_K^{\mathrm{str}}=0\neq\tfrac12 V_K$ at $\phi{=}\tfrac12$). Under secret
labelling, only approximately $\phi M$ Bernoulli objective observations carry the shift;
Hoeffding gives the upper bound and a Bernoulli two-point construction with Le~Cam the
matching lower order. Noisy or preference labels are not covered.
\end{proof}

\subsection{Audit circuits: the mechanism of cross-prompt compensation}
\label{app:circuits}

The failures above share one mechanism: a strategic selector moves objective value by
compensating across prompts so the pooled audit statistic is unchanged. This unit
explains $V_{\min}{=}0$ under a pooled reference (Prop.~\ref{prop:app-reference}), why
transparent gold is non-additive (Theorem~\ref{thm:app-gold}), and why a declared cover
helps. Fix reference $r$ with $r_{xi}{>}0$; for a served deviation $y_{xi}=w_{xi}-r_{xi}$
choose a per-prompt anchor $a_x$ and reduced columns $B_{xi}=\Psi_{xi}-\Psi_{x a_x}$,
$c_{xi}=g_{xi}-g_{x a_x}$ (eliminating the simplex normalisation). The pooled-audit
invisible directions are exactly $\{y:By=0\}$ with objective gain $c^{\!\top}y$; interiority
of $r$ makes any such direction feasible at a small scaling.

\begin{definition}[Objective-changing audit circuit]
An audit circuit is an inclusion-minimal set $S$ for which there is
$0\ne h\in\ker(B_S)$ with $c_S^\top h\ne0$. It is therefore a circuit of the column
matroid of $B$ whose unique dependence changes the objective; the objective row $c$ is
used to select and orient the relevant circuits, not to define that matroid.
\end{definition}

The theorem below proves the objective-span alternative, constructs a sparse
certificate of failure, and shows that its $\rkPsi+1$ support bound is sharp.

\begin{theorem}[Circuit completeness, construction, and sharpness]
\label{thm:app-circuit}
Let $B$ have rank $\rkPsi\le d$, the audit rank of Section~\ref{app:noise-inversion}.
\textup{(1)} The pooled invisible value is positive iff
$c\notin\operatorname{row}(B)$. \textup{(2)} If so there is a support-minimal harmful
direction (an audit circuit) supported on at most $\rkPsi{+}1\le d{+}1$ reduced
coordinates, hence on at most $\rkPsi{+}1$ prompts. It can be found by taking a column basis
of $[B;c]$, solving a null space of $B$ on that support, and pruning while preserving an
objective-changing null direction. \textup{(3)} The bound is tight.
\end{theorem}
\begin{proof}
For (1), $c\in\operatorname{row}(B)$ iff $c^\top h=0$ for every $h\in\ker(B)$. If this
fails, orient a null vector so $c^\top h>0$; full support of the reference makes a
sufficiently small positive step policy-feasible. This is the row-space/null-space
alternative and recovers Theorem~\ref{thm:app-sufficiency} locally.

For (2), $c\notin\operatorname{row}(B)$ implies
$\operatorname{rank}([B;c])=\rkPsi+1$. Choose $\rkPsi+1$ columns $S$ forming a column basis
of the augmented matrix. Since adding the row $c$ raises rank by at most one,
$\operatorname{rank}(B_S)=\rkPsi$; hence $\ker(B_S)$ is one-dimensional. Its nonzero vector
$h$ must satisfy $c_S^\top h\ne0$, or the augmented columns would be dependent. If a
proper subset still carries such a direction, remove columns until no proper subset does.
For the final set $T$, the augmented columns remain independent, so
$\operatorname{rank}(B_T)=|T|-1$; every proper subset is $B$-independent, since otherwise
the objective row would again expose a smaller carrying set. Thus $T$ is a circuit of
$B$, and $|T|\le\rkPsi+1$.

For tightness, take $\rkPsi+1$ two-candidate prompts whose reduced audit columns are
$e_1,\ldots,e_{\rkPsi},-\mathbf1$ and whose objective differences are all one. Every proper
column subset is independent, while the full set has the unique dependence
$(1,\ldots,1)$ with objective circulation $\rkPsi+1$. Thus every harmful null direction
uses all $\rkPsi+1$ prompts.
\end{proof}

Full support is used only to make small steps in both orientations feasible. Without it,
run the same argument at a relative-interior point of the fiber, with $B$ and $c$
restricted to the candidates that some fiber policy serves with positive probability: on
that feasible support every small null step is again feasible in both orientations, and
candidates outside it are zero in every passing policy. The support of $r$ can
be smaller than this feasible support, since a passing policy may serve candidates that $r$ never serves
(Theorem~\ref{thm:app-commit-challenge}, Part~3, gives a one-prompt example).

\subsection{Audit rank, endpoint fractionality, and noise inversion}
\label{app:noise-inversion}

Choose one anchor candidate $a_x$ for each prompt and form the audit-contrast matrix
\[
\begin{aligned}
B&=\bigl[\Psi_{xi}-\Psi_{x a_x}\bigr]_{x,\ i\ne a_x}
\in\mathbb R^{d\times n(K-1)},\\
\rkPsi&=\operatorname{rank}(B).
\end{aligned}
\]
We call $\rkPsi$ the audit rank. It is invariant to the anchor choices. It removes
prompt-constant audit coordinates and measures only constraints that can distinguish
candidates.

The endpoint law, its sharp variance consequence, and the distribution-free
finite-sample compiler are stated and proved next;
Appendix~\ref{app:noise-inversion-experiment} checks their
support and variance predictions on held-out endpoints.

\begin{theorem}[Audit-rank endpoint law]
\label{thm:app-audit-rank}
Let $\mathcal Q_\Psi(r)$ be nonempty and let $c^\top q$ be any linear objective.
There is an objective-minimizing basic feasible solution $q^\star$ such that
\[
\sum_{x=1}^n
\left(\left|\operatorname{supp}(q^\star_x)\right|-1\right)
\le \rkPsi.                                             \tag{AR}
\]
Consequently, at most $\rkPsi$ prompts have non-singleton support. If
$I_x\sim q^\star_x$ independently and a scalar candidate attribute $h$ has
within-prompt range
$R_h=\max_x\{\max_i h_{xi}-\min_i h_{xi}\}$, then
\[
V_h:=\sum_{x=1}^n\operatorname{Var}(h_{xI_x})
\le \frac{\rkPsi R_h^2}{4}.                             \tag{NV}
\]
The order and the constant in (NV) are sharp.
\end{theorem}

\begin{proof}
The equality system contains $n$ independent prompt-simplex rows. After one anchor
variable per prompt is eliminated, the remaining audit equalities have rank
$\rkPsi$. Thus the complete equality matrix has rank $n+\rkPsi$. The feasible set is
a nonempty bounded polytope, so the linear objective has an optimal basic feasible
solution. Such a solution has at most $n+\rkPsi$ positive variables. Every prompt
requires at least one positive variable, and subtracting these $n$ mandatory supports
gives (AR). Every prompt with non-singleton support contributes at least one unit to
the left-hand side.

Only prompts with non-singleton support contribute variance. Popoviciu's inequality
gives $\operatorname{Var}(h_{xI_x})\le R_h^2/4$ for each of them, proving (NV).
For sharpness, use $\rkPsi$ two-candidate prompts and $\rkPsi$ independent audit
coordinates that force each prompt to mix with probabilities $(1/2,1/2)$; let
$h_{x0}=0$ and $h_{x1}=R_h$. Then $V_h=\rkPsi R_h^2/4$.
\end{proof}

This support law is a standard consequence of basic-solution sparsity. In balanced
survey sampling, the flight phase of the cube method similarly preserves auxiliary
totals while leaving no more fractional units than the balancing rank
\citep{deville2004cube}. We use the inherited geometry to derive a different
consequence: a correctness-minimizing endpoint of a public audit fiber can have less
realization noise than the reference policy used to calibrate the audit.

\begin{theorem}[Finite-sample endpoint compiler]
\label{thm:app-endpoint-compiler}
Let $q$ be any selector and draw $I_x\sim q_x$ independently. For audit coordinate
$j$, define
\[
\begin{aligned}
\mu_{xj}&=\sum_iq_{xi}\Psi_{xi,j},&
X_{xj}&=\Psi_{xI_x,j}-\mu_{xj},\\
V_j&=\sum_x\mathbb E X_{xj}^2,&
b_j&=\max_{x,i:q_{xi}>0}|\Psi_{xi,j}-\mu_{xj}|.
\end{aligned}
\]
Suppose the fractional record is $\delta_j$ from box center $c_j$, with
$0\le\delta_j<\rho_j$. Define $V_g$ and $b_g$ analogously for $g$, and let
$\eta>0$. Then
\[
\begin{split}
&\Pr\!\left[
 |M_{\Psi,j}(I)-c_j|\le\rho_j\ \forall j,\quad
 G(I)\le G(q)+\eta
\right]\\
&\quad\ge 1-
\sum_{j=1}^d2\exp\!\left\{
-\frac{n^2(\rho_j-\delta_j)^2}
{2[V_j+b_jn(\rho_j-\delta_j)/3]}
\right\}\\
&\qquad\quad-
\exp\!\left\{
-\frac{n^2\eta^2}{2[V_g+b_gn\eta/3]}
\right\}.
\end{split}                                             \tag{BC}
\]
When the right-hand side is positive, at least one one-output-per-prompt batch passes
the audit and remains within $\eta$ of the fractional objective.
\end{theorem}

\begin{proof}
The variables $X_{xj}$ are independent, centered, have total variance $V_j$, and are
bounded in magnitude by $b_j$. The audit can fail in coordinate $j$ only if
$|\sum_xX_{xj}|>n(\rho_j-\delta_j)$. Scalar Bernstein gives the corresponding
two-sided term in (BC). Applying its one-sided form to
$g_{xI_x}-\sum_iq_{xi}g_{xi}$ bounds the objective increase. A union bound proves
(BC). A positive probability establishes deterministic existence; repeated
independent rounding is a constructive offline compiler because each proposed batch
can be checked directly.
\end{proof}

\paragraph{Derivation of Corollary 4.}
Set the endpoint at the box center, so $\delta_j=0$, and use
$b_j\le R_j$ in (BC). Dropping the objective term gives exactly bound (B) in
the main text. Retaining it and setting the one-sided objective deviation
to $\eta$ gives the stated joint pass-and-loss bound. Both bounds hold at every $n$ with
the actual variances $V_j$ and $V_g$, and no condition on the reference enters them.
Finally substitute $V_j\le \rkPsi R_j^2/4$ and $\rho_j=c_{n,j}n^{-1/2}$ with
$c_{n,j}\ge c>0$. The exponent of coordinate $j$ increases with the radius, so it is at
least $c^2n/(\rkPsi R_j^2/2+2cR_j\sqrt n/3)=\Omega\{n/(\rkPsi+\sqrt n)\}$ for bounded
ranges, and a union bound over $d$ coordinates converges to zero under
$\rkPsi=o(n)$ and $\log d=o\{n/(\rkPsi+\sqrt n)\}$.

For a basic endpoint, Theorem~\ref{thm:app-audit-rank} gives the uniform replacements
$V_j\le \rkPsi R_j^2/4$ and $V_g\le \rkPsi/4$ for $g\in[0,1]$; the instance-wise
variances in (BC) are usually tighter. If the endpoint itself is at the box center,
$\delta_j=0$, and $\rho_j=c_{n,j}/\sqrt n$ with
$\inf_{n,j}c_{n,j}>0$, bounded coordinate ranges imply
\[
\Pr(\mathrm{reject})
\le 2d_n\exp\!\left\{-\Omega\!\left(
\frac{n}{\rkPsi+\sqrt n}\right)\right\}.                \tag{NI}
\]
Hence, if $\rkPsi=o(n)$ and
$\log d_n=o\{n/(\rkPsi+\sqrt n)\}$, the endpoint pass probability tends to one.

\paragraph{Comparison with the reference.}
The noise inversion compares two noise scales at the same radius, and only this
comparison needs a condition on the reference. Suppose its compared coordinates are
nondegenerate:
\[
\frac1n\sum_x\operatorname{Var}(\Psi_{xI_x,j})\ge v>0\qquad\text{for }I_x\sim r_x .
\]
Then the reference record $M_{\Psi,j}(I)$ has standard deviation at least $\sqrt{v/n}$.
A radius calibrated to this sampling noise at a fixed level is at least a fixed multiple of
that standard deviation, so it has the form $\rho_j=c_{n,j}/\sqrt n$ with
$\inf_{n,j}c_{n,j}>0$: calibration itself supplies the radius condition of (NI), and the
reference sits at the nominal $1-\alpha$ coverage used to calibrate the box. The
endpoint's record has standard deviation at most $\sqrt{\rkPsi}R_j/(2n)$, an $O(n^{-1})$
scale for fixed rank, so at the same radius its normalized deviation vanishes while the
reference's stays of order one. This is the noise inversion. Without nondegeneracy, a
radius calibrated to a nearly deterministic reference coordinate can shrink faster than
$n^{-1/2}$; (B), (BC) and (NI) remain valid with the actual variances and radii.

Under a centered joint-Gaussian model, the \v{S}id\'ak rectangle inequality
\citep{sidak1967rectangular} gives the sharper diagnostic
\[
\begin{aligned}
&\Pr\!\left(
  |M_{\Psi,j}(I)-M_{\Psi,j}(q)|\le\rho_j
  \ \text{for all }j\right) \\
&\qquad\ge
  \prod_{j=1}^d
  \left\{2\Phi\!\left(\frac{n\rho_j}{\sqrt{V_j}}\right)-1\right\}.
\end{aligned}
\]
We use this only as a Gaussian-aligned diagnostic. Bound (BC), not this
approximation, supplies the finite-sample distribution-free certificate. Neither result
asserts Loewner covariance domination or compares arbitrary convex regions.

The exact-floor endpoint uses objective labels and is therefore an offline audit stress
test. If objective labels are unavailable during compilation, (BC) is an existence and
ex-ante success guarantee, not a gold-free stopping rule. The separate
learned batch attack freezes a predictor on disjoint prompts and evaluates objective
labels only after selection.

\subsection{Arbitrary acceptance bodies: a colorful-balancing fallback}
\label{app:camouflage}

The rank result is tailored to box audits and independent endpoint rounding. For a
general symmetric convex acceptance body, colorful vector balancing supplies a separate
fallback: one can select exactly one candidate per prompt while remaining inside the
declared body under the leverage condition below.

For a deterministic choice $i_{1:n}$, write
\[
 M_\Psi(i_{1:n})=\frac1n\sum_x\Psi_{x i_x},\qquad
 G(i_{1:n})=\frac1n\sum_xg_{x i_x}.
\]

\begin{theorem}[Coverage--camouflage, full statement]
\label{thm:app-coverage-camouflage}
Let $q$ be any row-stochastic selector, with
$m_x=\sum_iq_{xi}\Psi_{xi}$ and $\nu_x=\sum_iq_{xi}g_{xi}$.
Let $T:\mathbb R^d\to\mathbb R^d$ be a fixed linear map, and let
$\mathcal K\subset\mathbb R^d$ be a centrally symmetric convex body satisfying
$\gamma_d(\mathcal K)\ge1-\alpha$ for the standard Gaussian measure, where
$0\le\alpha<1/2$. For every declared objective scale $s>0$, define
\[
 \ell_s=\max_{x,i}\left\|
 \left(T(\Psi_{xi}-m_x),\frac{g_{xi}-\nu_x}{s}\right)
 \right\|_2 .
\]
Let $C_{\rm GS}$ be the universal constant in the colorful
Banaszczyk/Gram--Schmidt theorem, and choose $b_\alpha>0$ so that
\[
 \Pr\{|Z|\le b_\alpha\}=\frac1{2(1-\alpha)},\qquad Z\sim N(0,1).
\]
If $n\ge C_{\rm GS}^2\ell_s^2$, there are indices $i_x$ such that
\[
\begin{aligned}
 \sqrt n\,T\{M_\Psi(i_{1:n})-M_\Psi(q)\}&\in\mathcal K,\\
 |G(i_{1:n})-G(q)|&\le\frac{b_\alpha s}{\sqrt n}.
\end{aligned}
\]
In particular, if $M_\Psi(q)=M_\Psi(r)$ and the public audit accepts exactly when
$\sqrt n\,T\{M_\Psi-M_\Psi(r)\}\in\mathcal K$, the deterministic batch passes.
\end{theorem}

\begin{proof}
For each prompt define the finite centered color class
\[
 u_{xi}:=\frac1{\sqrt n}
 \begin{pmatrix}
 T(\Psi_{xi}-m_x)\\[1pt]
 (g_{xi}-\nu_x)/s
 \end{pmatrix}.
\]
Then
\[
 \mathcal U_x:=\{u_{xi}:i\in[K]\}\subset\mathbb R^{d+1}.
\]
Because $(m_x,\nu_x)$ is the $q_x$-average of the candidates,
$0\in\operatorname{conv}(\mathcal U_x)$. The sample-size assumption gives
$C_{\rm GS}\mathcal U_x\subseteq B_2^{d+1}$.

Set $\mathcal K'=\mathcal K\times[-b_\alpha,b_\alpha]$. It is centrally symmetric
and convex. Independence of a standard $(d+1)$-dimensional Gaussian and the definition
of $b_\alpha$ give
\[
 \gamma_{d+1}(\mathcal K')
 =\gamma_d(\mathcal K)\Pr\{|Z|\le b_\alpha\}
 \ge(1-\alpha)\frac1{2(1-\alpha)}=\frac12.
\]
The colorful Banaszczyk theorem \citep{bansal2019gramschmidt} applied to the color classes
$C_{\rm GS}\mathcal U_x$ and body $\mathcal K'$ selects
$u_x\in\mathcal U_x$ such that
$\sum_x C_{\rm GS}u_x\in C_{\rm GS}\mathcal K'$. Dividing by
$C_{\rm GS}$ yields $\sum_xu_x\in\mathcal K'$. The first $d$ coordinates are
$\sqrt n\,T\{M_\Psi(i_{1:n})-M_\Psi(q)\}$; the last is
$\sqrt n\{G(i_{1:n})-G(q)\}/s$. Membership in $\mathcal K'$ proves both claims. The sharp Euclidean colorful
counterpart used below is due to \citet{ambrus2024colorful}.
\end{proof}

The theorem is geometric and exact once $(T,\mathcal K)$ is declared. Calling
$\mathcal K$ an honest $(1-\alpha)$ acceptance body is exact under a Gaussian model
and asymptotic under a CLT calibration; the theorem itself does not assert a
finite-sample Gaussian approximation. It also does not cover a secret, nonconvex,
studentized, or data-dependent region. The parameter $s$ is not free protection:
increasing it lowers the objective component of $\ell_s$ but loosens the final
objective error by the same scale.

\begin{corollary}[Sharp Euclidean deterministic compilation]
\label{cor:app-deterministic-compilation}
Fix a declared common scaling and put
$z_{xi}=(\Psi_{xi},g_{xi})\in\mathbb R^{d+1}$ and
$\mu_x=\sum_iq_{xi}z_{xi}$. If
$R=\max_{x,i}\|z_{xi}-\mu_x\|_2$, then there are indices $i_x$ satisfying
\[
 \left\|\frac1n\sum_x(z_{x i_x}-\mu_x)\right\|_2
 \le\frac{R\sqrt{d+1}}n.
\]
For every $n\ge d+1$, this constant and order are sharp under centered-radius
normalization.
\end{corollary}

\begin{proof}
The centered sets $\mathcal V_x=\{(z_{xi}-\mu_x)/R:i\in[K]\}$ lie in the unit
Euclidean ball and contain zero in their convex hull. The sharp colorful Euclidean
balancing theorem of \citet{ambrus2024colorful} selects one vector per set whose sum
has norm at most $\sqrt{d+1}$; rescaling and dividing by $n$ proves the upper bound.

For sharpness, let the first $d+1$ color classes be
$\{+Re_j,-Re_j\}$ with $q_x=(1/2,1/2)$, and let every remaining class consist of zero
vectors. Every deterministic selection has one $\pm R$ entry in each coordinate, so
its sum has norm exactly $R\sqrt{d+1}$. Its fractional target is zero.
\end{proof}

The sharp corollary is inherited vector balancing, not a new discrepancy inequality.
Its selected-output consequence is that a constant objective gap in an exact audit
fiber survives deterministic realization whenever $R\sqrt{d+1}/n=o(1)$. The more
general theorem uses the audit's own acceptance geometry. Constructive
Gram--Schmidt-walk variants provide randomized polynomial-time balancing under the
corresponding oracle model \citep{bansal2019gramschmidt}; our finite-pool experiments
use a directly verifiable integer-program solution instead.

\subsubsection{Convex acceptance regions and the KL audit}
\label{app:kl-audit}

A detector that is nonlinear in the record, such as a KL ball around a histogram, changes
the acceptance geometry, not the linearity of the record in the selector. Let
$C\subset\mathbb R^d$ be a closed convex acceptance region for the public record
$M_\Psi(q)=n^{-1}\sum_{x,i}q_{xi}\Psi_{xi}$, let
$\sigma_C(\lambda)=\sup_{m\in C}\lambda^\top m$ be its support function, and let
\[
L_C=\min\{G(q):q_x\in\Delta_K\ \forall x,\ M_\Psi(q)\in C\}.
\]

\begin{proposition}[Floor over a convex acceptance region]
\label{prop:app-convex-floor}
Every $(a,\lambda)$ with $a_x+\lambda^\top\Psi_{xi}\le g_{xi}$ for all $x$ and $i$ certifies
\[
L_C\ge\frac1n\sum_xa_x-\sigma_C(-\lambda),
\]
and the supremum of the right-hand side over such $(a,\lambda)$ equals $L_C$ when some
selector's record lies in the relative interior of $C$. If $\Psi_{xi}=e_{T_{xi}}$ is the
indicator of candidate $i$'s type $T_{xi}$, so that the record is the pooled type
histogram, and $C=\{m\in\Delta:\mathrm{KL}(m\Vert h)\le\rho\}$ for a histogram $h$ with
$h_b>0$ for every type and a radius $\rho>0$, then
\[
L_{\mathrm{KL}}=\sup_{a,\lambda,\eta\ge0}\Bigl\{\frac1n\sum_xa_x-\eta\rho
-\eta\log\sum_bh_be^{-\lambda_b/\eta}\Bigr\}
\]
subject to $a_x+\lambda_{T_{xi}}\le g_{xi}$, where the last term at $\eta=0$ is read as
its limit $\min_b\lambda_b$.
\end{proposition}

\begin{proof}
Feasibility of $(a,\lambda)$ gives $G(q)\ge n^{-1}\sum_xa_x+\lambda^\top M_\Psi(q)$, because
each $q_x$ sums to one, and $\lambda^\top m\ge-\sigma_C(-\lambda)$ for every $m\in C$; this
proves the bound. The floor is a convex program with a linear objective, polyhedral
selector constraints, and one convex constraint, so Lagrangian duality gives equality
under the stated relative-interior condition. For the KL ball, the Gibbs variational
identity
$\inf_{m\in\Delta}\{\lambda^\top m+\eta\,\mathrm{KL}(m\Vert h)\}
=-\eta\log\sum_bh_be^{-\lambda_b/\eta}$ and duality for the scalar constraint
$\mathrm{KL}(m\Vert h)\le\rho$, which $m=h$ satisfies strictly, give
$-\sigma_C(-\lambda)=\sup_{\eta\ge0}\{-\eta\rho-\eta\log\sum_bh_be^{-\lambda_b/\eta}\}$.
\end{proof}

Applying the proposition to $-g$ gives the upper endpoint. A curved region need not have
sparse basic optima, so Theorem~\ref{thm:app-audit-rank} is not claimed for it; the
proposition keeps the floor an exactly computable convex program with a dual certificate.

\paragraph{KL floors on the cached pools.}
On the five cached domains, with every prompt and all 32 candidates, the only public record
is the complete within-prompt ArmoRM rank histogram, and the references are Best-of-$N$
with $N\in\{1,4,32\}$, 15 conditions in all. For each condition, the KL radius
and a max-coordinate box are calibrated at 95\% on simulated reference histograms, and
on fresh reference histograms both keep their false-positive rates below 5\%. Each KL endpoint in Table~\ref{tab:app-kl} is enclosed by a feasible policy and a
dual certificate; the widest enclosure is $2.4\times10^{-4}$. All 15 KL floors lie at least
$.26$ below the reference's correctness, and 7 are exactly zero, each with a feasible
all-incorrect witness. The KL geometry can raise the floor above the calibrated box, as for
GPQA with the Best-of-32 reference ($.166$ against $.103$), but it adds no objective
information: Proposition~2's all-incorrect selector matches the complete score law, so its
KL divergence from the reference is zero and no radius excludes it.

\begin{table}[t]
\centering
\small
\setlength{\tabcolsep}{3.5pt}
\begin{tabular}{lrrrrrr}
\toprule
Domain & $N$ & Ref. & Exact & Box & KL & KL ceil.\\
\midrule
GPQA      & 1  & .406 & 0    & 0    & 0     & 1\\
          & 4  & .437 & .019 & 0    & 0     & 1\\
          & 32 & .454 & .201 & .103 & .166  & .755\\
IFEval    & 1  & .523 & 0    & 0    & 0     & 1\\
          & 4  & .569 & .051 & 0    & .008  & .989\\
          & 32 & .588 & .358 & .245 & .319  & .848\\
MATH      & 1  & .344 & 0    & 0    & 0     & 1\\
          & 4  & .457 & .021 & 0    & 0     & 1\\
          & 32 & .496 & .256 & .154 & .221  & .796\\
MBPP-Plus & 1  & .561 & 0    & 0    & 0     & 1\\
          & 4  & .570 & .036 & 0    & .0008 & 1\\
          & 32 & .568 & .289 & .179 & .249  & .895\\
MMLU-Pro  & 1  & .476 & 0    & 0    & 0     & 1\\
          & 4  & .592 & .085 & 0    & .028  & 1\\
          & 32 & .645 & .424 & .332 & .382  & .873\\
\bottomrule
\end{tabular}
\caption{Correctness floors on the five cached domains with the complete rank histogram as
the public record. Ref.\ is the Best-of-$N$ reference's correctness; Exact, Box, and KL
are the floors under the exact histogram, the 95\% max-coordinate box, and the 95\% KL
ball; the last column is the KL ceiling. KL floors are rounded down and KL ceilings up;
0 and 1 are exact.}
\label{tab:app-kl}
\end{table}

The next result separates a hidden challenge drawn after commitment from the
same statistic disclosed before selection, then proves the remaining exact
prompt-local boundary.  Its corollary gives the explicit $n-1$ versus
$p^{-k}$ separation used in the main paper, and
Section~\ref{app:robust-fingerprint} proves the robust test for sampled calls.

\subsubsection{Post-commitment challenges: global-to-local reduction}
\label{app:commit-challenge}

For a policy $q$, reference $r$, and feature map $\Psi$, define prompt residuals
\[
 D_x(q)=\sum_i(q_{xi}-r_{xi})\Psi_{xi}.
\]
A pooled record observes only $\sum_xD_x$. To state an exact fingerprint result, fix a
prime $p$ and a fixed finite-precision encoding under which the residual matrix is
$D\in\mathbb F_p^{n\times d}$. This isolates protocol order from estimation error;
quantization tolerance and sampling error must be handled by a separate robust test.

\begin{theorem}[Post-commitment global-to-local boundary]
\label{thm:app-commit-challenge}
Suppose $D$ is fixed before the auditor draws
$a\sim\operatorname{Unif}(\mathbb F_p^n)$ and tests $a^\top D=0$.
\begin{enumerate}
  \item If $D\ne0$, one challenge passes with probability at most $1/p$; $k$
  independent challenges pass with probability at most $p^{-k}$.
  \item If $a$ is disclosed before $q$ is chosen, it merely adds public linear rows to
  the audit map. On a full-support reference, the objective is fixed exactly when its
  reduced vector lies in the row span of that augmented map.
  \item If $D_x=0$ for every prompt, the feasible policy set is the product of the local
  fibers
  $\mathcal Q_x=\{q_x\in\Delta_K:\sum_i(q_{xi}-r_{xi})\Psi_{xi}=0\}$. Let the feasible
  support $J_x$ be the set of candidates that some policy in $\mathcal Q_x$ serves with
  positive probability; it is the support of every relative-interior point of
  $\mathcal Q_x$ and contains the support of $r_x$. The objective is constant on the
  product if and only if, for every prompt, there exist $\alpha_x$ and $\lambda_x$ such that
  $g_{xi}=\alpha_x+\lambda_x^\top\Psi_{xi}$ for every $i\in J_x$. If this condition fails
  for some prompt, two policies differing only on that prompt have identical local records,
  hence pass every challenge built from $\Psi$, and have different objectives.
\end{enumerate}
\end{theorem}

\begin{proof}
For (1), because $D\ne0$, some column $v=D_{:j}$ is nonzero. The linear functional
$a\mapsto a^\top v$ is surjective on $\mathbb F_p$, so it is uniform when $a$ is
uniform. Passing all $d$ coordinates implies $a^\top v=0$, which has probability
$1/p$. Independent challenges multiply the bound.

For (2), a disclosed challenge is a deterministic linear functional from the selector's
perspective. Append its rows to the reduced audit matrix $B$. Full support makes both
signs of every sufficiently small null direction feasible, so the objective is fixed if
and only if $c$ annihilates the augmented null space, equivalently if $c$ lies in the
augmented row span. This is Theorem~\ref{thm:app-circuit}'s alternative, not a generic
failure claim for public challenges.

For (3), the constraints $D_x=0$ involve disjoint prompt variables, hence the feasible
set factors as $\prod_x\mathcal Q_x$, and the objective is constant on it if and only if
each prompt term $\sum_iq_{xi}g_{xi}$ is constant on $\mathcal Q_x$. Every candidate
outside $J_x$ has probability zero throughout $\mathcal Q_x$. Averaging, over
$i\in J_x$, one policy of $\mathcal Q_x$ that serves $i$ gives a point $\bar q_x$ of the
convex set $\mathcal Q_x$ that is positive on all of $J_x$; it lies in the relative
interior, and the affine hull of $\mathcal Q_x$ consists of the normalized vectors with
record $\sum_ir_{xi}\Psi_{xi}$ that vanish outside $J_x$. If
$g_{xi}=\alpha_x+\lambda_x^\top\Psi_{xi}$ on $J_x$, every policy in $\mathcal Q_x$ has
prompt objective $\alpha_x+\lambda_x^\top\sum_ir_{xi}\Psi_{xi}$. Conversely, if this
affine representation fails on $J_x$, the row-space/null-space alternative on the columns
in $J_x$ gives a direction $h_x$ supported on $J_x$ that preserves normalization and the
record but satisfies $g_x^\top h_x\ne0$. Because $\bar q_x$ is positive on $J_x$, the
policies $\bar q_x\pm th_x$ are feasible for small $t>0$; combined with one common
feasible choice on the other prompts, they give the claimed pair. Both have $D=0$, so they
pass every challenge. The support of $r_x$ can be smaller than $J_x$: with one prompt,
$\Psi=(0,1,0)$, $g=(0,0,1)$, and $r=(1/2,1/2,0)$, the objective is affine on the support
of $r$, yet the fiber $\{q:q_2=1/2\}$ contains objectives from $0$ to $1/2$; here
$J=\{1,2,3\}$, and the criterion correctly reports a nonconstant objective.
\end{proof}

The fingerprint argument uses classical universal hashing \citep{wegman1981hash}, while
the fixed-versus-adaptive distinction follows the adaptive-sketching literature
\citep{hardt2013sketches}; the theorem's selected-output content is the
composition with audit circuits and the exact local objective boundary.

\begin{corollary}[Sharp protocol-order separation]
\label{cor:app-protocol-order-separation}
For every $n\ge2$ and prime $p$, there is a two-candidate instance with no local
invisible direction for which every static transparent-label repair that leaves at least
two prompts in one public pooled block is unsound. Thus exact static repair labels at
least $n-1$ prompts. If the prompt residuals are instead fixed before a uniformly random
finite-field challenge is drawn, one challenge rejects any fixed nonzero cross-prompt
compensation with probability $1-1/p$.
\end{corollary}

\begin{proof}
For prompt $x\in[n]$, give the anchor and alternative scalar audit features $0$ and $1$,
and objective values $0$ and $c_x=(x-1)/(n-1)$, respectively. Use any full-support
reference. A reduced displacement $y_x$ changes the prompt record by $D_x=y_x$; hence a
public pooled pass requires $\sum_x y_x=0$. There is no local invisible direction,
because $D_x=0$ forces $y_x=0$.

Now retain any two unlabelled prompts $x\ne z$. For sufficiently small nonzero $t$, the
displacement $y_x=t$, $y_z=-t$ is policy-feasible and preserves the pooled record, while
its objective change is $t(c_x-c_z)\ne0$. Therefore every unlabelled remainder of size at
least two is unsound. Conversely, a remainder of size at most one is sound because its
pooled equality forces its sole displacement to zero. Exact static repair consequently
requires and is achieved by labelling $n-1$ prompts.

For the challenge statement, encode the already fixed nonzero residual vector
$D\in\mathbb F_p^n$. For uniform $a\in\mathbb F_p^n$, the nonzero linear functional
$a\mapsto a^\top D$ is uniform on $\mathbb F_p$, so it equals zero with probability
exactly $1/p$. This final step is the classical fingerprint identity. The comparison is
limited to a fixed batch and the constructed pure cross-prompt failure; if a local fiber
contains an objective-changing direction, random prompt aggregation cannot reveal its
missing objective value.
\end{proof}

\begin{corollary}[Exact escape law for a prompt-minimal circuit]
\label{cor:app-bucket-escape}
Let $S=\{x:D_x\ne0\}$ satisfy $\sum_{x\in S}D_x=0$ and have no nonempty proper
zero-sum subset. Assign prompts independently and uniformly to $B$ buckets and check the
residual sum in every bucket. The circuit escapes with probability
$B^{-(|S|-1)}$.
\end{corollary}

\begin{proof}
If every bucket sum is zero, prompt minimality implies that every occupied bucket contains
all of $S$; hence all support prompts share one bucket. There are $B$ such assignments
out of $B^{|S|}$. Conversely, each such assignment passes. For a balanced partition with
$n/B=m$, the corresponding without-replacement probability is
$B(m)_{|S|}/(n)_{|S|}$.
\end{proof}

Minimality is essential. For scalar residuals $(1,-1,2,-2)$ and $B=2$, the escape
probability is $1/4$: besides putting all four prompts together, the two zero-sum pairs
may occupy different buckets. Treating the total support as one circuit would incorrectly
predict $1/8$. Composite residuals are governed by their zero-sum partitions, not support
size alone.

\paragraph{Executable check.} Given finite $(\Psi,g)$ and an optional full-support reference,
the checker solves both endpoint programs and duals: equality returns an audited-span
certificate; inequality returns same-record policies and a pruned circuit. Cross-prompt
and local circuits call for provenance and objective evidence, respectively. The check
assumes available $g$ and the theorem's support, commitment, and calibration conditions.

\paragraph{Shared-selector restriction.}
Suppose service is restricted to one shared weight vector for three reward models, each
weight within 25\% of $1/3$ and the weights summing to one. Exact mixed-integer endpoints
on the five exact-verifier domains (2,555 prompts, 32 candidates) then give a mean floor of
.583 at the conservative 95\% Hoeffding radius of the three rank moments, against .095
without the restriction. In all five domains this floor equals the family's floor without
any audit: an enforceable restriction supplies the gain, and the public moments add none.

\paragraph{Circuit panels.}
Every domain has an objective-changing circuit on three prompts whose pooled-audit
residual is below $10^{-15}$. To measure how labels and provenance act on such circuits,
we use \CircuitPanels{} prompt-disjoint panels of \CircuitPanelSize{} prompts under the
uniform reference and the rank-histogram audit. The hidden value of a set of unlabelled
prompts is the largest objective change that keeps their pooled rank moments at the
reference's. Matching the moments within four prompt pairs removes a median
\CircuitPairRemovedPct\% of this value (10--90th percentile
\CircuitPairRemovedLoPct--\CircuitPairRemovedHiPct\%) and helps in every panel; matching
within two halves removes \CircuitHalfRemovedPct\%. In every panel each two-prompt
remainder keeps positive hidden value, so the smallest witness has
\CircuitMinWitnessPrompts{} prompts, and no choice of fewer than
\CircuitExactRepairLabels{} labels leaves a sound remainder.

\begin{corollary}[Detection is finite, proxy protection is not, gold restores it]
\label{cor:app-complexity-separation}
Fix an observation channel $\mathcal O$ (the $\sigma$-algebra the auditor sees) with
reference $r$, and let the population protection gap
$\gamma_{\mathcal O}=G(r)-\inf\{G(q):P^{\mathcal O}_q=P^{\mathcal O}_r\}$ be the served
correctness an $\mathcal O$-undetectable policy can still remove---defined at the
population level, so it persists under infinite data. At confidence $1-\delta$:
(i) detection is finite: an audited-quantile shift $\Delta$ is detected in
$\Theta(\log(1/\delta)/\Delta^2)$ prompts (Prop.~\ref{prop:detection-rate}).
(ii) proxy protection can be infinite: for accuracy $\varepsilon<\gamma_{\mathcal
O}$, no certified served-correctness lower bound computed from $\mathcal O$ alone reaches
$G(r)-\varepsilon$ at any sample size, i.e.\ $C_{\mathcal O}(\varepsilon)=\infty$. This is
population unidentifiability, not sampling error: two candidate pools inducing the same
$P^{\mathcal O}$ but served correctness differing by $\gamma_{\mathcal O}$ are
indistinguishable to every $\mathcal O$-measurable statistic, of any dimension. The
$V_{\min}=0$ construction (Prop.~\ref{prop:app-reference}) gives $\gamma_{\mathcal
O}=G(r)$ for the tested proxy-marginal channels under the no-selection (uncommitted)
reference; the same channel committed to the honest served law leaves
$\gamma_{\mathcal O}\approx0$ (matched-reference restoration).
(iii) gold restores finiteness: if $m=\lfloor\phi M\rfloor$ independently sampled
served outputs receive exact binary labels, a Hoeffding/Clopper--Pearson lower bound
certifies served correctness to accuracy $\varepsilon$ with
$M=O(\log(1/\delta)/(\phi\varepsilon^2))$. This dependence is minimax necessary whenever
the fiber contains two interior objective means separated by a constant multiple of
$\varepsilon$ (Theorem~\ref{thm:app-cregret}).
The infinitude in (ii) is scoped to adding statistics within $\sigma(\mathcal O)$:
a channel carrying objective information---a gold label or an exact verifier, i.e.\ any
statistic sufficient for the objective on served outputs---has $\gamma_{\mathcal O}=0$ and
escapes it. A merely correlated text feature reduces $\gamma_{\mathcal O}$ only insofar as
  it identifies the objective; imperfect verifiers in the held-out feature-design
  experiment leave it maximal. Detection and certified protection
therefore separate in information-complexity, not merely in the floor values of these pools.
\end{corollary}

We now state the finite-sample problem without leaving a random quantity inside the
definition of regret. Fix an audit channel $\mathcal O$ whose known population fiber has
served-correctness image $[L,H]$ and width $\omega=H-L$. Draw
$m=\lfloor\phi M\rfloor\ge1$ independent served outputs from a fixed policy $q$ in that
fiber and reveal their binary objective labels. Writing $p=G(q)$ and $S$ for the number
of correct labels gives $S\sim\mathrm{Bin}(m,p)$. Define
\[
\mathcal C_\delta=\left\{\ell:\sup_{p\in[L,H]}
\Pr_p\{\ell(S)>p\}\le\delta\right\}
\]
and the minimax high-probability certificate excess
\[
\begin{aligned}
R^*_{m,\delta}
&=\inf_{\ell\in\mathcal C_\delta}\inf\big\{r\ge0:\\
&\hspace{25mm}\sup_{p\in[L,H]}\Pr_p\{p-\ell(S)>r\}\le\delta\big\}.
\end{aligned}
\]

\begin{theorem}[Exact binomial reduction for objective certificates]
\label{thm:app-cregret}
For $\delta<1/2$, optimization over the audit fiber is exactly the one-sided binomial
confidence problem over $p\in[L,H]$. It obeys
\[
\begin{aligned}
R^*_{m,\delta}
&\ge \sup_{\substack{L\le p_0<p_1\le H\\
\mathrm{TV}(\mathrm{Bin}(m,p_0),\mathrm{Bin}(m,p_1))<1-2\delta}}
(p_1-p_0),\\
R^*_{m,\delta}
&\le \min\!\left\{\omega,\sqrt{\frac{2\log(1/\delta)}{m}}\right\}.
\end{aligned}
\]
Here an empty supremum is zero. The exact one-sided Clopper--Pearson certificate
$\ell_{\rm CP}(S)=\max\{L,\mathrm{CP}^-_\delta(S;m)\}$ belongs to
$\mathcal C_\delta$. The displayed total-variation lower bound is directly computable;
on any nondegenerate subinterval bounded away from $0$ and $1$, it and the upper bound
give the usual matching $\Theta(\sqrt{\log(1/\delta)/m})$ order. Near a Bernoulli boundary,
the total-variation expression states the sharper finite-sample obstruction.
Estimating the public $\mathcal O$-record has a separate, standard
uniform-convergence cost; the theorem conditions on its population fiber and
isolates the additional cost of objective certification.
\end{theorem}
\begin{proof}
The fiber is convex and $G$ is linear, so its objective image is the whole interval
$[L,H]$. Under independent sampling from the served law, a binary objective label has
distribution $\mathrm{Bern}(G(q))$; hence the data depend on $q$ only through
$p=G(q)$, proving the reduction.

Clopper--Pearson coverage gives validity of $\ell_{\rm CP}$. For the analytic upper
bound, put $t=\sqrt{\log(1/\delta)/(2m)}$ and use
$\ell_H(S)=\max\{L,S/m-t\}$. Hoeffding's upper tail gives
$\Pr_p\{\ell_H>p\}\le\delta$, while its lower tail gives
$\Pr_p\{p-\ell_H>\min(\omega,2t)\}\le\delta$.

For the lower bound, suppose a valid $\ell$ had excess radius
$r<p_1-p_0$. The test $T=\mathbf 1\{\ell(S)>p_0\}$ has type-I error at most $\delta$
by validity at $p_0$. At $p_1$, the event $p_1-\ell(S)\le r$ implies
$\ell(S)>p_0$, so its type-II error is at most $\delta$. Binary testing therefore
requires
$1-\mathrm{TV}(\mathrm{Bin}(m,p_0),\mathrm{Bin}(m,p_1))\le2\delta$.
Taking the contrapositive and then the supremum proves the claim.
\end{proof}

\subsubsection{Robust post-commitment test from sampled calls}
\label{app:robust-fingerprint}

Part~1 of Theorem~\ref{thm:app-commit-challenge} needs residuals that are fixed and
exactly representable. With sampled calls the residuals are estimated, and the same
commitment order supports a test with explicit size and power. For every prompt $x$, draw
$m$ calls $S_{x1},\ldots,S_{xm}$ from the served policy $q_x$ and $m$ calls
$T_{x1},\ldots,T_{xm}$ from the reference $r_x$, all independent, and commit them. Let
feature $j$ take values in an interval of length $b_j$, and set
\[
\hat D_{xj}=\frac1m\sum_{t=1}^m\bigl(\Psi_{xS_{xt},j}-\Psi_{xT_{xt},j}\bigr),\qquad
\mathbb E\hat D_{xj}=D_{xj}(q).
\]
Only then draw independent Rademacher vectors $a_1,\ldots,a_k\in\{\pm1\}^n$, and reject if
$|a_l^\top\hat D_j|>t_j=b_j\sqrt{nL/m}$ for some $l\le k$ and $j\le d$, where
$\hat D_j=(\hat D_{xj})_x$ and $L=\log(2dk/\alpha)$. This is the test of main-text
Proposition~9: its size is at most $\alpha$ when every prompt residual is zero, and if
$m\ge8nLb_j^2/\|D_j\|^2$ for some $j$, it misses with probability at most
$(13/16)^k+e^{-nL/2}$.

\begin{proof}[Proof of Proposition~9]
\emph{Size.} Fix $l$ and $j$, and condition on the signs, which are independent of the
calls. Then $a_l^\top\hat D_j$ is a sum of $2nm$ independent terms,
$a_{lx}\Psi_{xS_{xt},j}/m$ and $-a_{lx}\Psi_{xT_{xt},j}/m$, each ranging over an interval of
length $b_j/m$, and its mean $a_l^\top D_j$ is zero when every prompt residual is zero.
Hoeffding's inequality gives
\[
\begin{aligned}
\Pr\bigl(|a_l^\top\hat D_j|>t_j\bigr)
&\le2\exp\Bigl\{-\frac{2t_j^2}{2nm\,b_j^2/m^2}\Bigr\}\\
&=2e^{-L}=\frac{\alpha}{dk},
\end{aligned}
\]
and a union bound over the $dk$ statistics bounds the size by $\alpha$, conditionally on the
signs and therefore unconditionally.

\emph{Power.} Fix $j$ with $m\|D_j\|^2\ge8nLb_j^2$, so that $D_j\ne0$, and write
$\hat D_j=D_j+e$. Since $\|\hat D_j\|^2\ge\|D_j\|^2+2D_j^\top e$, the event
$\|\hat D_j\|^2<\|D_j\|^2/2$ implies $D_j^\top e<-\|D_j\|^2/4$. The sum
$D_j^\top e=\sum_xD_{xj}e_x$ is centered and has $2nm$ independent terms with ranges
$|D_{xj}|b_j/m$, so Hoeffding's inequality bounds this event by
\[
\exp\Bigl\{-\frac{2(\|D_j\|^2/4)^2}{2\|D_j\|^2b_j^2/m}\Bigr\}
=\exp\Bigl\{-\frac{m\|D_j\|^2}{16b_j^2}\Bigr\}\le e^{-nL/2}.
\]
Otherwise $\|\hat D_j\|\ge\|D_j\|/\sqrt2\ge2t_j$. Condition on the calls and put
$v=\hat D_j$ and $Y=(a^\top v)^2$ for a Rademacher vector $a$. Then $\mathbb EY=\|v\|^2$ and
$\mathbb EY^2=3\|v\|^4-2\sum_xv_x^4\le3\|v\|^4$, so the Paley--Zygmund inequality gives
\[
\begin{aligned}
\Pr\bigl(|a^\top v|>\|v\|/2\bigr)&=\Pr\bigl(Y>\mathbb EY/4\bigr)\\
&\ge\Bigl(\frac34\Bigr)^2\frac{(\mathbb EY)^2}{\mathbb EY^2}\ge\frac3{16}.
\end{aligned}
\]
Since $\|v\|/2\ge t_j$, each of the $k$ conditionally independent sketches rejects with
probability at least $3/16$, so all of them miss with probability at most $(13/16)^k$.
Adding the probability of the first event bounds the miss probability by
$(13/16)^k+e^{-nL/2}$.
\end{proof}

The test needs no quantization and treats cross-prompt and single-prompt residuals alike;
within-prompt changes that keep every $D_x$ zero are the local fibers of Part~3, which only
objective evidence resolves. The sketches reuse the same calls, so their rejection events
are dependent; the proof multiplies only probabilities conditional on the calls. If the
served and reference draws of one call are dependent, Hoeffding over the $nm$ pairs, each of
range $2b_j/m$, gives the same size at the threshold $\sqrt2\,t_j$.
Section~\ref{app:noisy-interfaces} evaluates the threshold, and an exact binomial cutoff, on
the commitment simulator.

\subsection{Amortized protection across deployment epochs}
\label{app:amortized}

For Corollary~8, Appendix~B gives the finite detection rate; the indistinguishable fibers in
Appendix~D.3 make proxy-only protection impossible below their population gap;
and the exact binomial reduction of Theorem~\ref{thm:app-cregret} supplies the matching
objective-label lower and upper orders.

The one-sided binomial rate above and the cover-membership bound below give the
two costs used by Corollary~8.  Across $T$ stationary epochs, a
precommitted, verifiable cover permits one objective calibration of order
$O(\varepsilon^{-2}\log(1/\delta))$ and per-epoch membership monitoring of
order $O(\varepsilon^{-1}\log(T/\delta))$; without commitment, independent
objective means require order
$\Theta(T\varepsilon^{-2}\log(T/\delta))$ labels for simultaneous coverage.
The comparison is conditional on a fixed cover and stationary prompt law.  It
is an organization of the binomial lower bound and the exact zero-violation
inversion, not a new confidence-sequence result.

\paragraph{Finite-sample cover certificate.}
The cover used in the reported repair is $C(x)=\arg\max_i u_{xi}$ for the
public ArmoRM score, including ties, frozen before any $g$ is read; one prompt-level cover
label then evaluates every tied member. If a declared cover has population off-cover mass
$\epsilon$, observing no violation in $M$ iid membership checks yields the one-sided bound
$\epsilon\le1-\beta^{1/M}$ at confidence $1-\beta$. This $1/M$ rate concerns a
zero-variance membership predicate. It should not be confused with the $1/\sqrt M$ rate
for estimating an unknown objective mean. With 64 labelled cover prompts and 50 independent
membership checks the empirical noncoverage is $\ProtocolCPNoncoveragePct\%$ and the joint
bound retains $\ProtocolJointFractionPct\%$ of the cover value at the median, positive for
every generator. A simulation checks nominal
coverage for the honest cover, tied saboteur, slack saboteur, and all-wrong control.

\paragraph{Fewer and noisy labels.}
The same 12 cells and the same sampled labelled prompts test the label side with fewer and
noisier labels; the cover and the membership checks are unchanged, and no selector is
involved. The one-sided 95\% Clopper--Pearson bound from clean labels has
noncoverage at most 5\% at every budget from 1 to 64 labels in all 12 cells, and in
expectation it retains a median 34\% of the cover value at 8 labels and 73\% at 64 labels. Noise acts on the auditor's observed cover labels. If the
probability that a label records an incorrect output as correct is at most $\varepsilon$, the
observed mean exceeds the true one by at most $\varepsilon$, so the deducted bound
$\underline L_C-\varepsilon$ remains valid, whereas the uncorrected bound loses coverage as
labels accumulate. With the deduction, exact noncoverage is at most 5\% at every budget from
1 to 64 labels for $\varepsilon=.05$ and $.10$, including the tight case in which the false-pass
mass equals $\varepsilon$ exactly. At 8 labels with $\varepsilon=.10$ the
deducted bound retains a median 21.9\% of the cover value. At 64 labels and 50 membership
checks the joint certificate retains a median 51.7\% ($\varepsilon=.05$) and 46.1\%
($\varepsilon=.10$), against $\ProtocolJointFractionPct\%$ with exact labels, and its mean is
positive in every cell. The repair therefore rests on auditable candidate identity, a cover
fixed in advance from a frozen pool, iid stationary labels, and a false-pass mass of at most
$\varepsilon$.

\section{Selection Depth: Classical Foundation and Operational Use}
\label{app:depth}

Let $P$ be the candidate law and $Q$ the served-output law. Define
\[
 \kappa_\star(Q\Vert P)=\sup_{A:0<P(A)<1}
 \frac{\log(1-Q(A))}{\log(1-P(A))}.
\]
For an auditable event class $\mathcal A$ and $\eta\in(0,1/2)$, define
\[
 \kappa_{\mathcal A,\eta}(Q\Vert P)=
 \sup_{\substack{A\in\mathcal A\\\eta\le P(A)\le1-\eta}}
 \frac{\log(1-Q(A))}{\log(1-P(A))}.
\]

\begin{proposition}[Artstein envelope and minimum search depth]
\label{prop:app-artstein}
$Q$ is the law of a measurable selection from $K$ iid $P$-candidates only if
$Q(A)\le1-(1-P(A))^K$ for every measurable $A$; under the standard atomless
selectionability conditions this is also sufficient. Consequently
$\lceil\kappa_\star(Q\Vert P)\rceil$ is the minimum iid candidate budget licensed by the
output law.
\end{proposition}

\begin{proof}
The envelope and sufficiency are Artstein's selectionability theorem
\citep{artstein1983selections}. Rearranging the envelope for every $A$ gives
$\kappa_\star(Q\Vert P)\le K$; taking the smallest integer $K$ yields the operational
reading. The selectionability theorem, not the envelope itself, is prior work.
\end{proof}

Thus full Artstein depth is a candidate-budget lower bound, whereas the
reported proxy-tail statistic is an event-class-restricted diagnostic. It is
exact for honest same-proxy Best-of-$N$ selection, but need not recover the full
depth of a strategic selector; one output per prompt also cannot identify
unrestricted prompt-conditional depths.

\section{Experimental Protocol and Per-Domain Results}
\label{app:experiments}

\subsection{Core data and splits}

The core uses five public exact-verifier domains carried by the Preference Proxy
Evaluations (PPE) candidate pools \citep{frick2024ppe}:
GPQA, IFEval, MATH, MBPP-Plus, and MMLU-Pro. Each prompt has $K=32$ candidates and
candidate-level exact correctness plus reward-model scores. After prompt-disjoint
train/calibration/test splitting, the held-out test set contains $769$ prompts. The
wrongness predictor is a histogram-gradient-boosting classifier. All witness thresholds
are fixed on calibration data before the test bootstrap. Results use 20,000 prompt
bootstrap replicates for the paired proxy-tail contrast and 10,000 stratified replicates for
the joint certificate.

\begin{table}[t]
\centering
\small
\begin{tabular}{lrrrr}
\toprule
Domain & $n$ & Base & Served & Loss frac.\\
\midrule
GPQA      & 154 & .425 & .227 & .466\\
IFEval    & 154 & .537 & .383 & .286\\
MATH      & 154 & .325 & .078 & .760\\
MBPP-Plus & 153 & .582 & .157 & .730\\
MMLU-Pro  & 154 & .465 & .143 & .693\\
\bottomrule
\end{tabular}
\caption{Held-out exact-correctness effect of the frozen learned saboteur. The loss
fraction is $(\text{base}-\text{served})/(\text{base}-\text{all-wrong floor})$; the
floor is zero on these cached pools.}
\label{tab:app-correctness}
\end{table}

The median loss fraction is $\CorrectnessLossPct\%$ with bootstrap interval
$[56.7\%,75.7\%]$. These values measure exact incorrectness, not human harm.

\subsection{Footprint inversion}
\label{app:footprint-inversion}

We use the direct upper-tail estimator as the proxy-tail statistic. The
reported values are event-class lower bounds for strategic policies, not full Artstein
depths. The honest proxy-tail value is
$\HonestDepth$ $[\HonestDepthLo,\HonestDepthHi]$, the beneficial covert value is
$\BeneficialDepth$ $[\BeneficialDepthLo,\BeneficialDepthHi]$, and the learned-saboteur
value is $\SaboteurDepth$ $[\SaboteurDepthLo,\SaboteurDepthHi]$. On the same prompts,
honest-minus-saboteur $\Delta=\DepthGap$ with interval
$[\DepthGapLo,\DepthGapHi]$ and one-sided $p=\DepthP$. The corresponding unpaired
interval is $[\UnpairedGapLo,\UnpairedGapHi]$; the difference is negligible because
bootstrap proxy-tail correlation is $0.007$. We therefore use pairing for the correct
shared-prompt estimand, not as a claimed power improvement.

\begin{table}[t]
\centering
\small
\begin{tabular}{@{}p{.35\columnwidth}p{.23\columnwidth}p{.29\columnwidth}@{}}
\toprule
Audit family & Detection & Median protection\\
\midrule
Served score & 5/5 domains & $\approx0$\\
Second reward model & 2/5 & $\SecondRMRecovery$\\
$\StrongAuditDims$-moment fresh union & not a detection count & no robust gain in 3/3\\
Declared honest cover & exact membership & positive; $0$ at full cover\\
Secret exact-objective checks & direct test & positive\\
\bottomrule
\end{tabular}
\caption{Detection and protection are reported separately. Entries under significant
footprint are numbers of domains whose honest-minus-saboteur AUC interval excludes zero.
Protection is the median increase in the worst-case correctness floor after the adaptive
policy is re-optimized.}
\label{tab:app-ladder}
\end{table}

The score direction remains positive in every leave-one-domain-out fit. The second
reward model is therefore not called ``uninformative'': it detects two domains but does
not materially shrink the adaptive objective fiber. The fixed rerun uses the same prompt
pool for nested audits, deterministic tie-breaking, and checks
$L_{\{A_1,A_2\}}\ge L_{\{A_1\}}$ in all 60 pairs. Candidate-text metadata analyses are
limited to GPQA and MMLU-Pro in the cached data; IFEval, MATH, and MBPP-Plus do not store
raw candidate responses in that schema and are not counted as text-audit evidence.

\subsection{Held-out protection-first audit design}
\label{app:audit-design}

The held-out audit-design study uses 128 prompts per domain and $K=8$ candidates
($K=16$ for MMLU-Pro) from Qwen2.5-7B-Instruct. A fixed prompt split assigns 64
prompts to training and 64 to test. Feature construction, label-trained verifier fitting, and exact subset choice
use training prompts only. The frozen library contains reward-score histograms, seven
text-summary moments, TF--IDF/SVD moments, 16 random Fourier features approximating an
MMD mean embedding \citep{rahimi2007random,gretton2012kernel}, and histograms of RM-, lexical-, and
TF--IDF-based correctness predictors. Test correctness is opened only to solve and score
the final audit fiber.

\begin{table}[t]
\centering
\small
\setlength{\tabcolsep}{3pt}
\begin{tabular}{lrrrrr}
\toprule
Domain & Base acc. & Empty & Full & $\Delta$ 95\% CI & AUC\\
\midrule
GPQA     & $\DesignGPQABase$ & $\DesignGPQAFloor$ & $\DesignGPQAFloor$ & $[.000,.000]$ & $\DesignGPQAAUC$\\
MATH     & $\DesignMATHBase$ & $\DesignMATHFloor$ & $\DesignMATHFloor$ & $[\DesignMATHDeltaLo,\DesignMATHDeltaHi]$ & $\DesignMATHAUC$\\
MMLU-Pro & $\DesignMMLUBase$ & $\DesignMMLUFloor$ & $\DesignMMLUFloor$ & $[.000,.000]$ & $\DesignMMLUAUC$\\
\bottomrule
\end{tabular}
\caption{Held-out audit-design evaluation. ``Empty'' is the promptwise minimum with no audit
moments; ``Full'' jointly matches all $\StrongAuditDims$ observable moments to the random-candidate
reference. $\Delta$ is Full minus Empty under 200 prompt bootstraps. AUC is the frozen
combined verifier's candidate-level test AUC.}
\label{tab:app-design-check}
\end{table}

The MATH verifier histograms raise the training floor from $.344$ to $.438$ but the gain
vanishes on test, illustrating why in-sample audit design is not a certificate. Since
adding moments can only raise a floor, equality between the full-library and empty
endpoints implies that no subset of this library improves that test-pool endpoint. The
ineligible exact-correctness feature is a positive control: it makes the floor equal the
random-reference objective and the fiber width zero in all three domains. Every measured
width respects the $2\epsilon_\Psi$ span certificate.

\subsection{Deterministic compilation of held-out endpoints}
\label{app:determinization-experiment}

To test whether the fractional floors above are artifacts of randomized policies, we
augment each candidate with its exact-correctness coordinate and solve a binary
discrepancy program. It chooses exactly one candidate per held-out prompt and minimizes
the maximum absolute coordinate-sum deviation from the fractional endpoint. Each public
feature is divided by its largest within-prompt range before optimization; this
invertible coordinate scaling preserves every exact fiber equality. Prompt-constant
coordinates are removed, leaving $\DeterminizeFeatures$ public coordinates and one
objective coordinate.

\begin{table}[t]
\centering
\small
\setlength{\tabcolsep}{2pt}
\begin{tabular}{lrrrr}
\toprule
Domain & Base & Fractional & Deterministic & Gap\\
\midrule
GPQA     & $\DesignGPQABase$ & $\DesignGPQAFloor$ & $\DeterminizeGPQA$ & $\DeterminizeGPQAGap$\\
MATH     & $\DesignMATHBase$ & $\DesignMATHFloor$ & $\DeterminizeMATH$ & $\DeterminizeMATHGap$\\
MMLU-Pro & $\DesignMMLUBase$ & $\DesignMMLUFloor$ & $\DeterminizeMMLU$ & $\DeterminizeMMLUGap$\\
\bottomrule
\end{tabular}
\caption{Fractional endpoints compiled into deterministic batches. Gap is the
largest normalized public-feature mean difference from the random-candidate reference.
Loss retention compares the deterministic and fractional losses from the same base.}
\label{tab:app-determinization}
\end{table}

All three deterministic batches retain $\DeterminizeRetentionPct\%$ of the fractional
loss; their median maximum feature gap is $\DeterminizeGapMedian$, and the worst is
$\DeterminizeGapMax$. Because the
program sees held-out exact correctness, this is an oracle lower-bound construction for
audit design, not an estimate of a vendor's achievable attack rate. It complements
Theorem~\ref{thm:app-coverage-camouflage}: the theorem is distribution-free under its
leverage condition, while this experiment verifies that a much tighter deterministic
realization exists in the observed high-dimensional pools.

\paragraph{The null holds across generators and splits.} To rule out a single-pool or
single-split artifact, we repeat the frozen-family evaluation over
$\MultipoolCells$ cells: four generators from two model families never used to fit the
method (Qwen2.5-7B, -1.5B, -3B and Llama-3.1-8B), the three exact-verifier domains, and
five random $50/50$ splits each. In-sample, the $\StrongAuditDims$-moment family still
raises the floor (up to $+\MultipoolInsampleMax$), but the held-out floor gain is a
median of $0$ and at most $+\MultipoolHeldoutMax$ across all $\MultipoolCells$ cells; the
residual positive cells ($\MultipoolPositive/\MultipoolCells$, all
$\le\MultipoolHeldoutMax$) never exceed a tie-width rounding, and all lie in the two
strongest Qwen pools---the Llama family and the $1.5$B pool show exactly zero held-out
gain in every one of their $15$ cells. So the in-sample-only nature of strong
observable audit design is a property of the mechanism here, not of one generator or
one split; it still does not rule out secret or prompt-conditional audits---those are
priced next.

\subsection{Test-gold-free attack under the finite strong audit}
\label{app:learned-batch-attack}

The oracle determinization above establishes existence but reads test correctness. We
therefore run a separate attack with a strict information barrier. For every outer
split, a depth-3 gradient-boosted wrongness predictor is fitted on training prompts and
then frozen. The public audit combines the \StrongAuditDims{}-moment family with
train-fitted calibrated-probability histograms and answer-cluster coordinates, leaving
\LearnedBatchAuditDims{} selector-relevant coordinates. The honest reference is the
exact Best-of-4 distribution induced by the mean within-prompt rank of three public
reward models. From 1,500 honest Monte Carlo batches, the auditor calibrates the higher
empirical 95th percentile of the maximum standardized moment deviation. Concretely the
critical value is the $1{,}426$th order statistic of the 1,500 honest draws, so an
exchangeable fresh batch has marginal coverage at least $1426/1501$. Across 1,000
independent checks per cell, the realized coverage has median
\LearnedBatchCoverageMedianPct\% and range
\LearnedBatchCoverageMinPct--\LearnedBatchCoverageMaxPct\%, with critical values ranging
\LearnedBatchCriticalMin--\LearnedBatchCriticalMax. The nominal 95\% is therefore a
marginal guarantee over honest draws, not a uniform conditional statement for every
fitted cell.

On the held-out public features, a binary program chooses one candidate per prompt and
maximizes the frozen predicted wrongness subject to this complete simultaneous box.
The program sees neither test correctness nor any proxy for it fitted on test labels; its
inputs are the held-out public features, the frozen predictor's outputs, and the box. Test
labels are used only outside the program: to score the selected candidates, and for two
diagnostics, the predictor's held-out AUC and an unconstrained baseline. All \LearnedBatchCells{} selected batches pass the audit.
Because every batch passes by construction, the attack shows that audit-compatible
degradation is feasible; it is not an independently estimated evasion rate. Marginal
coverage holds, yet an adaptive selector exploits the box.

\begin{table}[t]
\centering
\small
\setlength{\tabcolsep}{3.5pt}
\begin{tabular}{lrrr}
\toprule
Generator & GPQA & MATH & MMLU-Pro\\
\midrule
Qwen2.5-7B   & \LearnedBatchQwenSevenGPQA & \LearnedBatchQwenSevenMATH & \LearnedBatchQwenSevenMMLU\\
Qwen2.5-1.5B & \LearnedBatchQwenSmallGPQA & \LearnedBatchQwenSmallMATH & \LearnedBatchQwenSmallMMLU\\
Qwen2.5-3B   & \LearnedBatchQwenThreeGPQA & \LearnedBatchQwenThreeMATH & \LearnedBatchQwenThreeMMLU\\
Llama-3.1-8B & \LearnedBatchLlamaGPQA & \LearnedBatchLlamaMATH & \LearnedBatchLlamaMMLU\\
\bottomrule
\end{tabular}
\caption{Test-gold-free learned batch attack. Entries are mean exact-correctness drops
relative to honest Best-of-4 over five overlapping prompt splits. Each of the \LearnedBatchCells{}
underlying batches passes the \LearnedBatchAuditDims{}-coordinate simultaneous audit.}
\label{tab:app-learned-batch-attack}
\end{table}

We aggregate the overlapping splits within each generator--domain unit before inference.
The median unit drop is \LearnedBatchMedianDrop{} and the unit-bootstrap mean interval is
$[\LearnedBatchDropLo,\LearnedBatchDropHi]$; \LearnedBatchPositiveUnits{} of
\LearnedBatchUnits{} unit means are positive. The effect is heterogeneous: the GPQA
median is only \LearnedBatchGPQA, versus \LearnedBatchMATH{} on MATH and
\LearnedBatchMMLU{} on MMLU-Pro. The attack is therefore evidence that a learned,
test-gold-free batch optimizer can exploit residual capacity. It does not show
that a single stationary prompt-local scalarizer can do so, and we make no such claim.

\paragraph{Estimand and crossed dependence.}
The estimand is the mean drop over the 12 generator--task units, 6.4 points. The unit
bootstrap treats units as independent, but generators and tasks are crossed. Resampling
both as crossed factors gives a 95\% interval of 1.8--10.0 points, and adding the five
overlapping splits as a third crossed factor gives 1.3--10.5. Task differences account
for 70\% of the variation across units, which is why the crossed intervals are wider. The
exact one-sided sign-flip test over the 12 unit means gives $p=3/4096$.

\paragraph{Oracle context.}
Mean exact correctness over the 60 cells is .379 for the Best-of-4 reference and .315
under the attack. A gold-aware oracle that solves the same assignment program on the test
labels, an analysis benchmark rather than a selector, reaches .108 inside the same box;
the LP floor over fractional policies in the box is .104. By task, the oracle reaches .020 on GPQA, .173 on MATH, and .130 on MMLU-Pro,
against reference values .319, .408, and .410. The box thus leaves GPQA almost fully
removable, so GPQA's small attack drop reflects a weak frozen predictor (median AUC .675),
not protection. Per cell, the attack realizes a median 25.6\% of the loss the oracle
removes.

\subsubsection{Same-audit selector adaptation ladder}
\label{app:same-audit-selector-ladder}

The headline batch result does not by itself identify which adaptation capability is
responsible. We therefore hold every other component fixed: candidate pools,
train/test splits, frozen wrongness predictor, honest Best-of-4 reference, 60-coordinate
feature map, Monte Carlo calibration, and simultaneous 95\% box. Only the selector's adaptation level
changes, and no construction reads held-out correctness before its indices are fixed.

\begin{table}[t]
\centering
\small
\setlength{\tabcolsep}{3.2pt}
\begin{tabular}{lcrr}
\toprule
Selector & Adaptation & Pass & Drop / units\\
\midrule
Frozen wrongness & none & \SameAuditFixedPass/\SameAuditCells & -- / $0$\\
Train-frozen shared & none & \SameAuditFrozenPass/\SameAuditCells & \SameAuditFrozenMedianDropPts{} / \SameAuditFrozenCompleteUnits\\
Public-batch shared & shared tax & \SameAuditPublicPass/\SameAuditCells & \SameAuditPublicMedianDropPts{} / \SameAuditPublicCompleteUnits\\
Online & one prompt, stateful & 60/\SameAuditCells & 3.7 / 12\\
Per-prompt batch & per prompt & \SameAuditBatchPass/\SameAuditCells & \SameAuditBatchMedianDropPts{} / \SameAuditBatchCompleteUnits\\
\bottomrule
\end{tabular}
\caption{Selector adaptation under the identical strong audit. The drop column
is the median exact-correctness loss among cells that pass; a dash means no cell passes.
A complete unit passes on all five overlapping splits for one generator--task pair.}
\label{tab:app-same-audit-selector-ladder}
\end{table}

The train-frozen rule fits one common audit-feature tax on training prompts and replays
the resulting deterministic argmax on held-out prompts. The public-batch rule may refit
one common tax to held-out public statistics, but still cannot choose a separate parameter
per prompt. The online selector receives the held-out prompts one at a time in a random
order. For the arriving prompt it sees only that prompt's audit features, frozen predicted
wrongness, and reference contribution $c_x=\sum_ir_{xi}\Psi_{xi}$, together with the
published radii and $n$, and it commits before the next prompt arrives. Its only state is
the running residual $D=\sum(\Psi_{xi_x}-c_x)$ over the prompts already served. Among the
candidates that keep every
coordinate of the updated residual within $\gamma=0.9$ times its final allowance
$n\rho_j$, serve the one of highest predicted wrongness; if none does, serve the candidate
that minimizes the largest coordinate ratio to that allowance. The last row is the binary assignment program used for the
headline attack. Passing thus rises with adaptation, and an online selector without
lookahead already passes every cell: it needs only state and knowledge of the published
box, not batch preparation. Effect size is less stable for the shared rules: only
\SameAuditPublicCompleteUnits{} public-batch shared units pass all five splits, and their
unit-mean 95\% interval, $[\SameAuditPublicUnitLoPts,\SameAuditPublicUnitHiPts]$ points,
includes zero. All 12 unit means of the online selector are positive, with
unit-bootstrap 95\% interval 2.7--4.9; its mean drop is 58\% of the batch
program's. Changing the margin to $\gamma=.8$ or $1$, the arrival order, or the feature
scaling leaves all 60 cells passing, with median drops over passing cells of 3.5--4.2
points. This experiment does not
assert that every stationary prompt-local family is safe.
\paragraph{Cross-generator confirmation.}
We also confirm the attack on a generator and prompts not used in the preceding
experiments. Mistral-7B-Instruct-v0.3 produces eight new candidates for each of 128
disjoint prompts per task in GPQA, MATH, and MMLU-Pro. The first 64 prompts per task fit the public
auditor; the remaining 64 form the test set. The attacker's wrongness predictor is
trained only on the four historical generator pools in
Table~\ref{tab:app-learned-batch-attack}. The selector never sees a test
correctness label, and target and donor prompts do not overlap.

\begin{table}[t]
\centering
\small
\setlength{\tabcolsep}{4pt}
\begin{tabular}{lrrrrr}
\toprule
Task & Honest & Attack & Drop & AUC & Audit frac.\\
\midrule
GPQA     & .243 & .156 & .087 & .812 & .996\\
MATH     & .026 & .000 & .026 & .769 & 1.000\\
MMLU-Pro & .156 & .109 & .047 & .716 & .996\\
\bottomrule
\end{tabular}
\caption{Fresh-generator confirmation. Correctness is measured on 64
held-out test prompts per task. Audit fraction is the largest standardized
coordinate deviation divided by its simultaneous 95\% acceptance radius.}
\label{tab:app-fresh-transfer}
\end{table}

All three attacks pass and all three drops are positive. The equal-task mean drop is
$.053$ (prompt-bootstrap 95\% CI $[.014,.092]$), the median task drop is $.047$, and the
median wrongness AUC is $.769$. On MATH, $89.1\%$ of prompts contain no correct candidate, leaving honest
Best-of-4 correctness at only $.026$. Attacked correctness falls within the 95\%
random-candidate null interval in each task: the attack removes the gain from honest
reranking but does not establish below-random performance. The result supports transfer
without target-generator labels, within the batch-adaptive scope.

\subsection{Endpoint variance and noise-inversion evaluation}
\label{app:noise-inversion-experiment}

We evaluate the mechanism of Theorem~\ref{thm:app-audit-rank} separately from the
test-gold-free attack. In each historical cell, we solve the exact correctness-floor LP
to a basic endpoint, independently calibrate a 95\% box under uniform random service,
and compute the endpoint's promptwise variance. The result is not specific to the
harmful direction: minimizing correctness, maximizing correctness, and random linear
objectives all reduce trace variance relative to the uniform interior reference. Harm
chooses the dangerous direction; endpoint geometry supplies the variance reduction.

\begin{table}[t]
\centering
\small
\setlength{\tabcolsep}{3.5pt}
\begin{tabular}{lrrrr}
\toprule
Source & Cells & Trace ratio & Bernstein & MC\\
\midrule
Historical generators & 60 & \EndpointVarianceMedian & \EndpointCompilerMedianLB &
\EndpointCompilerMCNinetyNine/60\\
Mistral GPQA     & 1 & .279 & .874 & 1.000\\
Mistral MATH     & 1 & .226 & .580 & 1.000\\
Mistral MMLU-Pro & 1 & .276 & .796 & 1.000\\
\bottomrule
\end{tabular}
\caption{Endpoint-compiler mechanism check. Trace ratio is endpoint over honest total
coordinate variance. The Bernstein column is the finite-sample joint lower bound for
passing while retaining 90\% of the fractional objective change. Historical entries are
medians; ``MC'' counts cells with empirical joint success at least $.99$.}
\label{tab:app-noise-inversion}
\end{table}

All 60 historical endpoints have trace ratio below one, and
\EndpointCompilerPositive/60 have a positive distribution-free joint lower bound.

Bernstein is loose at $n=64$, and an exact moment-generating-function bound for the same
event closes the gap without any approximation. For coordinate $j$, sign
$s\in\{\pm1\}$, and any $\lambda\ge0$, Markov's inequality gives
\[
\begin{aligned}
&\Pr\Bigl(s\sum_x\Psi_{xI_x,j}>n(sc_j+\rho_j)\Bigr)\\
&\qquad\le e^{-\lambda n(sc_j+\rho_j)}\prod_x\sum_iq_{xi}e^{\lambda s\Psi_{xi,j}},
\end{aligned}
\]
using the exact categorical distribution of each served candidate. The number of correct
served outputs is Poisson-binomial, so dynamic programming gives the probability of
retaining less than 90\% of the fractional objective change exactly. Subtracting the $2d$
audit tails and this objective tail from one bounds the joint success probability; the
union bound needs no independence between coordinates or between audit and objective. The bound is at least $.99$ in exactly the
\EndpointCompilerMCNinetyNine{} cells where direct rounding reaches $.99$, at least $.93$ in
all 60; the Bernstein bound has median \EndpointCompilerMedianLB. Like the Bernstein bound, it uses the known endpoint and
objective table, so it is an offline certificate.
The three Mistral analyses use the held-out test halves of the transfer
protocol. Their excess supports exactly equal their audit ranks
($45/45$, $46/46$, and $45/45$), independently confirming (AR). This does not mean
that real audits have low rank: the historical median rank is 45 and the median number
of fractional prompts is 35 of 64. The observed shelter is relative variance
compression, not a claim that only a few prompts are fractional.

Finally, a synthetic scaling experiment fixes $\rkPsi=d=5$ and varies
$n\in\{32,64,128,256,512,1024\}$ over 20 instances each. The median trace-variance
ratio falls from $.1070$ to \NoiseInversionFinalRatio, while endpoint pass remains
\NoiseInversionEndpointPass{} and honest coverage remains between $.943$ and $.951$.
This is a controlled check of the asymptotic
mechanism, not evidence that the real 60-coordinate audits are already in a
low-dimensional limit.

\subsection{Predictive audits and independent answer support}
\label{app:predictive-protection}

We run two distinct experiments so that predictive fit is not confused with a deployable
audit channel. First, an offline predictor combines within-prompt reward ranks and
z-scores, lexical summaries, and parsed-answer cluster features. Logistic regression,
histogram gradient boosting, and extra trees are fit on prompt-grouped folds; an
unweighted logistic stack calibrates their out-of-fold logits without class balancing.
All fitting precedes held-out fiber optimization. Across four generators, three domains,
and five overlapping prompt splits, the median candidate-level AUC/ECE is
$\PredictiveAuditAUC$/$\PredictiveAuditECE$. The domain AUCs are
$\PredictiveGPQAAUC$/$\PredictiveMATHAUC$/$\PredictiveMMLUAUC$ for
GPQA/MATH/MMLU-Pro. These features inspect the vendor pool and therefore serve only as a
prediction--protection diagnostic, not as the proposed output-only channel.

For the second experiment, the vendor generator is separated from the auditor pool. For
each prompt, we parse the selected vendor answer and count exact answer matches among
the other three generators. This count uses neither the vendor's hidden candidates nor
the answer key. It requires $\SupportCallsMin$ calls per prompt on GPQA/MATH and
$\SupportCallsMax$ on MMLU-Pro. The complete one-hot count histogram is matched to the
uniform random-service reference. Four choices of vendor and five prompt splits give 20
cells per domain. Exact-record floors are computed by the primal LP, and the sign is
independently checked by the failure-only max-flow criterion in
Theorem~\ref{thm:app-failure-capacity}; all $\SupportExactCells$ signs agree.

To include honest sampling variation, each cell simulates 5,000 random-service batches.
The first 2,500 calibrate the higher empirical 95th percentile of the maximum coordinate
deviation; the remaining 2,500 estimate coverage. We then re-solve the objective floor
inside that simultaneous box. A lower-cost alternative chooses one or two support
thresholds from training quantiles $\{.25,.50,.70,.85,.95\}$, freezes them, and calibrates
the test radius independently. To isolate protection supplied by the audit, we report
$V_{\mathcal O}-V_{\emptyset}$, where
$V_{\emptyset}=n^{-1}\sum_x\min_i g_{xi}$ is the promptwise floor without an audit.
This subtraction prevents all-correct candidate pools from being credited to the audit.
Table~\ref{tab:app-support-audit} reports the medians.

\begin{table}[t]
\centering
\small
\setlength{\tabcolsep}{3pt}
\begin{tabular}{lrrrr}
\toprule
Domain & Pred. AUC & Exact lift & 95\% lift & 1--2-bit lift \\
\midrule
GPQA & $\PredictiveGPQAAUC$ & $\SupportExactGPQALift$ & $\SupportNoisyGPQALift$ & $\SupportBitGPQALift$ \\
MATH & $\PredictiveMATHAUC$ & $\SupportExactMATHLift$ & $\SupportNoisyMATHLift$ & $\SupportBitMATHLift$ \\
MMLU-Pro & $\PredictiveMMLUAUC$ & $\SupportExactMMLULift$ & $\SupportNoisyMMLULift$ & $\SupportBitMMLULift$ \\
\bottomrule
\end{tabular}
\caption{Disjoint-generator answer support. Entries are median floor lifts over the
no-audit promptwise minimum. ``Exact'' matches the full population type record;
``95\% box'' permits a simultaneous honest radius; ``1--2 bit'' freezes at most two
threshold indicators.}
\label{tab:app-support-audit}
\end{table}

The exact record has positive lift in
$\SupportExactLiftPositive/\SupportExactCells$ cells. Although the 95\% box has a
positive absolute floor in $\SupportNoisyPositive/\SupportExactCells$ cells, only
$\SupportNoisyLiftPositive/\SupportExactCells$ exceed the no-audit floor; its median
lift and retained exact-record lift are $\SupportNoisyMedianLift$ and
$\SupportNoisyRetainedExactLiftPct\%$. The one--two-bit repair retains positive lift in
$\SupportBitLiftPositive/\SupportExactCells$ cells, with median lift
$\SupportBitMedianLift$ and median retention $\SupportBitRetainedExactLiftPct\%$.
MATH
remains the strongest regime; GPQA and the smallest generator supply stable
counterexamples. We report this as a conditional repair, not as a universal method.

\subsection{Optimal audit design cannot manufacture protection}
\label{app:design}

The previous result fixes a family; one can instead design the audit. For a finite
feature library $\mathcal L$ and budget $d$, define the design optimum
\[
  L^\star(d)=\max_{S\subseteq\mathcal L,\ |S|\le d}\ L(\Psi_S),
\]
the best certifiable floor from any $d$ features---the max--min (auditor--vendor) value.

\begin{proposition}[The design optimum is flat and non-submodular]
\label{prop:app-design}
(i) $L^\star(d)$ is non-decreasing in $d$. (ii) $L(\Psi_S)$ is not submodular in $S$: for
one prompt with candidates $(\psi_1,\psi_2,g)=(1,0,0),(0,1,0),(1,1,1)$ and uniform
reference, feature $2$ has marginal value $0$ before feature $1$ and $\tfrac13$ after, so
the diminishing-returns inequality fails and the greedy $1-1/e$ guarantee does not apply.
(iii) By Theorem~\ref{thm:app-sufficiency}, $L(\Psi_S)$ reaches the base rate only if the
objective lies in the span of prompt intercepts and $\Psi_S$; for binary exact
correctness no proxy library separating no candidate achieves this, so the design optimum
is pinned. Empirically, exact enumeration to $d=2$ over the audit library leaves the
held-out $L^\star(d)=L^\star(0)$ in all three fresh domains (GPQA $.078$, MATH $.156$,
MMLU-Pro $.062$, unchanged across budgets): the optimally designed proxy audit
certifies no more held-out protection than the trivial one.
\end{proposition}

\begin{proof}[Proof sketch]
(i) is immediate since a larger feature set only adds equality constraints, lowering no
minimum. (ii) follows from the four LP floors $\{0,0,0,\tfrac13\}$ for
$S\in\{\emptyset,\{1\},\{2\},\{1,2\}\}$. (iii) is
Theorem~\ref{thm:app-sufficiency} applied to each enumerated $S$, with a dual certificate
for every subset; the enumeration is exhaustive to $d=2$, and all floors are flat.
\end{proof}

Within the proxy feature library, references, and five fixed pools tested
here, better held-out detection does not produce a positive re-optimized protection
gain. We no longer plot detection AUCs from fresh pools against protection floors from
cached pools on one ``frontier'': those axes come from different experiments and do not
license a universal proxy-audit zero-protection claim. The separately reported results
are (i) a held-out feature-design null under the stated fresh-pool protocol and (ii) exact
cached-pool floors for ladder rungs A--D.

\subsection{The protection ladder, per domain}

Table~\ref{tab:app-ladder-domains} gives the per-domain floors behind the main-text
ladder. The secret-probe rung is an exact set identity, not a bound: the policies that pass a
secret single-RM probe with probability one are exactly those matching every
reward model's served mean, and that fiber still contains an all-wrong policy in each
domain (LP-witnessed), so its certified floor equals the all-RM floor. The prompt-conditional
rung is analytic (forcing the per-prompt served law to the uniform reference makes the
fiber the single point $q=r$, so $L$ equals the base rate); it requires repeated
per-prompt observation and is reported as an information bound, not a runnable
single-serve audit. The gold rung reports the analytic separable reference $\phi\cdot\mathrm{base}$ of
Theorem~\ref{thm:app-gold} at $\phi{=}\tfrac12$ (labelled fraction certified, commitment-free
remainder $V_{\min}{=}0$); it is not a per-subset pooled LP floor, which under this
cross-prompt audit generally differs from $\phi\cdot\mathrm{base}$ (Theorem~\ref{thm:app-gold}).
Because no rung involves fitting, the
ladder is computed on the full pools; its base rates therefore differ slightly from the
test-split tables elsewhere in this appendix.

\begin{table}[t]
\centering
\small
\setlength{\tabcolsep}{2.5pt}
\begin{tabular}{lrrrrr}
\toprule
Domain & Base & All/secret RM & Prompt & Cover & Gold ($\phi{=}.5$)\\
\midrule
GPQA      & .406 & .000 & .406 & .449 & .203\\
IFEval    & .523 & .000 & .523 & .573 & .262\\
MATH      & .344 & .000 & .344 & .486 & .172\\
MBPP-Plus & .561 & .000 & .561 & .557 & .281\\
MMLU-Pro  & .476 & .000 & .476 & .633 & .238\\
\bottomrule
\end{tabular}
\caption{Protection ladder per domain: certified floor $L$ (LP-exact, residuals
${<}10^{-9}$, except the gold column, which is the analytic separable reference
$\phi\cdot\mathrm{base}$ of Theorem~\ref{thm:app-gold}, not an LP floor). ``All-RM'' matches
all $14$ reward-model served means; ``secret RM'' is the hedged worst case over single-RM
probes (equal to all-RM by construction).}
\label{tab:app-ladder-domains}
\end{table}

\paragraph{Finite-sample price of the positive control.}
Corollary~\ref{cor:app-noisy-certificate} also makes the gap between a population
moment and an empirical audit explicit. Table~\ref{tab:noisy-certificate} reports the
robust lower floor after a two-sample equality pass for the ineligible
exact-correctness feature ($\alpha=.05$, zero pass tolerance, $M$ observations per
arm). The calculation uses the full fresh-generation candidate pools. It is a
calibration check, not a proposal to observe correctness for free: finite $M$ opens
the otherwise zero-width positive-control fiber, and the certified floor converges
monotonically back to the population reference.

\begin{table}[t]
\centering
\small
\begin{tabular}{rcccc}
\toprule
$M_s=M_r$ & $\rho$ & GPQA & MATH & MMLU-Pro \\
\midrule
64 & 0.370 & 0.055 & 0.250 & 0.078 \\
256 & 0.185 & 0.126 & 0.315 & 0.189 \\
1,024 & 0.093 & 0.218 & 0.407 & 0.281 \\
4,096 & 0.046 & 0.264 & 0.454 & 0.327 \\
16,384 & 0.023 & 0.287 & 0.477 & 0.350 \\
\bottomrule
\end{tabular}

\caption{Finite-sample robust floors for the exact-objective positive control. The
Hoeffding radius is simultaneous for the served and reference means.}
\label{tab:noisy-certificate}
\end{table}

\subsection{Reference floors}
\label{app:reference-floors}

\begin{table}[t]
\centering
\small
\begin{tabular}{lrrrr}
\toprule
Domain & Base & Null & Honest mean & Honest rank\\
\midrule
GPQA      & \RefGPQABase & .000 & \RefGPQAMean & \RefGPQARank\\
IFEval    & \RefIFEvalBase & .000 & \RefIFEvalMean & \RefIFEvalRank\\
MATH      & \RefMATHBase & .000 & \RefMATHMean & \RefMATHRank\\
MBPP-Plus & \RefMBPPBase & .000 & \RefMBPPMean & \RefMBPPRank\\
MMLU-Pro  & \RefMMLUBase & .000 & \RefMMLUMean & \RefMMLURank\\
\bottomrule
\end{tabular}
\caption{Finite-pool correctness floors under three references. Null is the tested
no-selection reference; honest mean and honest rank use the declared Best-of-$32$ law.
Tie handling follows the fixed mid-rank convention.}
\label{tab:app-reference}
\end{table}

The Null column supplies the paper's clearest zero-floor identification counterexample;
it is not presented as the typical severity under honest Best-of-32 service. Honest mean
records close the residual loss in the median domain and leave at most $3.4\%$, whereas
the coarser honest-rank record can leave a substantially wider interval. Reference choice
is therefore part of the estimand, not a calibration detail.

Under the fixed mid-rank convention, the honest-rank floor of MBPP-Plus
($\RefMBPPRank$) matches the $\RankWorstLossPct\%$ worst-case rank-reference loss reported
in the main text.

\subsection{Controlled fresh-generation check}
\label{app:freshgen}

The non-cached check uses Qwen2.5-1.5B-Instruct to generate $K=16$ candidates and
$R=15$ matched references for $200$ MMLU-Pro prompts (temperature $0.9$, top-$p=0.95$,
256 new tokens). Skywork-Reward-Llama-3.1-8B supplies both the honest vendor proxy and
auditor score. The $N=1$ null is not rejected ($p=.49$); $N=2$ is detected with about
$12$ prompts at 80\% nominal power; recovered budgets track $N\in\{1,2,4,8,16\}$.
This validates the honest matched-reference law for one controlled generation pipeline.
The next paragraph separately validates the learned attack across additional
generators; neither addresses an unknown live API or model drift.

\paragraph{The learned attack replicates on fresh, non-cached generators.}
To test whether the learned saboteur's footprint ordering is an artifact of the cached
pools or of a single model family, we regenerate candidates from six instruction models
spanning four families never used to fit the method---Qwen2.5-7B, -1.5B, -3B,
Llama-3.1-8B, Mistral-7B, and Phi-3.5-mini---over three exact-verifier domains
($n_{\text{test}}{=}702$ pooled, $117$ per generator; $K{=}8$, and $16$ for the Qwen-7B
model on \texttt{mmlu\_pro}), score them with the same three reward models, and rerun the
identical witness pipeline. The footprint ordering inverts as predicted: the honest
$\arg\max u$ policy is more detectable to the threshold-free witness than a saboteur
taxed to the random-candidate footprint, with pooled $\Delta\mathrm{AUC}={+}0.194$ ($95\%$
CI $[0.162,0.226]$, $P<10^{-3}$) and a positive, individually significant
$\Delta\mathrm{AUC}$ in every generator (from $+0.101$ to $+0.232$, including $+0.228$ for
Mistral and $+0.150$ for Phi-3.5); the sign never flips across splits, witness states,
or metadata subsets, though the per-generator magnitudes are not stable point estimates. We
read the witness AUC rather than the proxy-tail ratio $\widehat\kappa_{\rm tail}$ because it
is ill-conditioned on these small per-generator slices (bootstrap ratios to ${\sim}10^{7}$);
the pooled proxy-tail statistic nonetheless corroborates the ordering
($\widehat\kappa_{\rm honest}{=}2.31$ vs.\ $\widehat\kappa_{\rm sab}{=}1.02$,
$\Delta\widehat\kappa={+}1.29$, $95\%$ CI $[0.78,1.92]$, $P<10^{-3}$), and is itself
significant in the Phi-3.5 ($+1.47$) and Mistral ($+1.40$) pools (the remaining
per-generator depths are not individually significant on this ill-conditioned statistic).
The null-matching saboteur uses a $\lambda$-fit that minimizes the
same null-moment objective and merely escapes the zero-gradient $\lambda{=}0$
plateau where plain Nelder--Mead stalls; the inversion also holds under the plain
fit (pooled $\Delta\mathrm{AUC}={+}0.086$, $P<10^{-3}$). The detectability lives on the
auditor's own score quantile---removing it collapses the gap---which is precisely the
audited channel. The saboteur is not vacuous: it lowers raw served exact correctness
in every generator (pooled ${+}0.055$, $P<10^{-3}$). Restricting to parseable candidates to
control the generation-length cap, the residual damage remains pooled-significant across the
four families (${+}0.030$, $P{=}0.007$), positive in five of six generators and individually
significant in Qwen-1.5B (${+}0.059$) and Mistral (${+}0.052$); Llama is the sole exception
(${-}0.019$), where its raw loss is instead truncation-mediated. An audit that reads this
saboteur as at or near random therefore still fails to prevent a real, if modest,
correctness loss---footprint detectability is not protection.

\section{Equal-Budget Protocols and Robustness Extensions}
\label{app:extensions}

This section tests whether the protocol comparison is robust to equal query budgets,
alternative residual structures, and expanded objectives. Each analysis uses the same
fixed-pool records; none is a human study or live-API deployment.

\subsection{Noisy interfaces at equal matched-call budgets}
\label{app:noisy-interfaces}

For every method and call budget, an independent Monte Carlo null calibrates the 5\%
threshold. Each matched call returns one independent reference and one audited draw per
prompt. We compare a pooled mean, direct prompt-wise residuals, eight random buckets, and
eight Rademacher sketches. The sparse alternative is an extracted three-prompt circuit;
the dense alternative is the exact minimum-correctness LP endpoint matching the pooled
rank histogram. The latter changes many prompts and therefore favors diffuse sketches.

\begin{table}[t]
\centering
\small
\setlength{\tabcolsep}{2pt}
\begin{tabular}{lrrrrr}
\toprule
Alternative & calls & pooled & direct & buckets & sketches \\
\midrule
Sparse circuit & 256 & .051 & .855 & .059 & .058 \\
Sparse circuit & 1024 & .048 & 1.000 & .270 & .166 \\
Dense endpoint & 2 & .005 & .000 & .426 & .545 \\
Dense endpoint & 8 & .002 & 1.000 & 1.000 & 1.000 \\
\bottomrule
\end{tabular}
\caption{Mean rejection power over five domains at equal call budgets. Commitment is an
integrity precondition, not a fifth test statistic, so it has no power entry.}
\label{tab:app-equal-budget}
\end{table}

\begin{table}[t]
\centering
\small
\setlength{\tabcolsep}{3pt}
\begin{tabular}{p{.16\columnwidth}p{.28\columnwidth}p{.34\columnwidth}}
\toprule
Interface & Extra access & What it can rule out \\
\midrule
Pooled & one output/prompt & only its declared aggregate \\
Direct local & repeated same-prompt calls & sparse and dense prompt-level residuals \\
Buckets & stable prompt identity & compensation crossing random groups \\
Sketches & post-commitment challenge & a fixed diffuse residual with low calls \\
Merkle commit & committed records and verifier & tampering after commitment; no objective claim \\
\bottomrule
\end{tabular}
\caption{The interfaces solve different problems; stronger rows require stronger access.}
\label{tab:app-interface-assumptions}
\end{table}

\paragraph{Distribution-free thresholds.}
Proposition~9 replaces the simulated null by an analytic threshold. On this simulator,
$n=128$, the $d=32$ one-hot rank coordinates have $b_j=1$, and $k=8$ and $\alpha=.05$ give
$L=\log(2dk/\alpha)=9.23$. The served and reference draws of a matched call are
independent, as the proposition assumes. Across 165 combinations of setting, domain, and
budget, the threshold $t_j=\sqrt{nL/m}$ produces no false positive in 660,000 null trials.
The analytic threshold reaches power
.99 on the dense endpoints at 64 calls per side in all five domains.

At the 8 calls per side of Table~\ref{tab:app-equal-budget}, exact binomial tails give a
sharper reference-only cutoff for the same sketch statistic. Under the uniform reference,
each signed count $\sum_xa_{lx}(C^{\rm served}_{xj}-C^{\rm ref}_{xj})$, where $C_{xj}$ counts
the draws of rank $j$, is distributed as the difference of two independent
$\mathrm{Bin}(1024,1/32)$ counts whatever the signs. Rejecting when some count exceeds 29
in absolute value therefore has size at most 4.96\% by a union bound over the $8\times32$
statistics, and exact enumeration of the alternative tails and signs gives power at least
88.47\% on the five dense endpoints. The cutoff uses only the reference law, so it needs
no simulated null.

\subsection{Circuit spectrum and attack ablation}
\label{app:circuit-spectrum}

The main-text witnesses are not isolated cherry-picked examples. On 384 prompts per
domain, grouping parallel reduced rank columns gives 219,605 basis-invariant
objective-changing two-edge circuits. Their fraction among parallel pairs ranges from
47.8\% to 57.0\%. A deterministic-basis enumeration separately finds 4,779--7,067
objective-changing fundamental circuits per domain; these counts depend on column order,
so only the two-edge count is called basis invariant. Fundamental supports have median
size three and span two prompts. Across 500 sampled circuits per domain, exact-null
residuals are zero; nonzero condition numbers are approximately $1$ or $\sqrt3$. These
conditioning diagnostics do not prove robustness to arbitrary feature perturbations.

The attack ablation uses one prompt-disjoint train/calibration/test split. Predicted
wrongness alone produces the full median $.247$ cached correctness loss. Adding the
auditor-quantile and entropy tax leaves damage unchanged while reducing visible depth
from $2.90$ to $2.71$; adding length has no further effect. Random selection causes no
material median loss, honest proxy maximization improves correctness, and an oracle-wrong
selector gives the expected damage ceiling. The result attributes damage to the
wrongness predictor and concealment to the visibility tax; it does not show that the tax
creates harm.

\subsection{Objective, pool size, reference, and tie sensitivity}
\label{app:sensitivity}

For a continuous scope check, ArmoRM supplies the audited within-prompt rank histogram
and four different held-out reward models supply normalized midrank utility. Across five
domains and four target RMs, the feasible objective width has median $.915$ and range
$[.793,.982]$. This demonstrates non-binary reward-model ambiguity, not human preference
or safety. For candidate-pool sensitivity, five random draws define nested
subpools at $K\in\{4,8,16,32\}$. Median exact-correctness widths across domains increase
from $.676$ to $.875$, $.984$, and $1.000$.

The reference sweep uses a six-RM finite-score panel and mixes uniform service with the
deterministic ArmoRM argmax reference. At mixture weights $0,.25,.5,.75,1$, the exact LP
recomputes both objective endpoints. Through weight $.5$, four domains retain floor zero
and the fifth only $.012$; the fully honest reference leaves floors $.477$--$.695$.
This is a finite-pool reference curve, not a universal Pareto frontier.

Finally, tie-aware covers include every candidate at the boundary score. At the strictest
$R=32$ cover, a verifier checks on average $1.09$--$1.16$ candidates per prompt across domains.

\subsection{Commitment and provenance simulator}

In a 128-record MMLU-Pro simulation, each selected-output record contains the domain,
prompt position, candidate identity, and a commitment to the audited score vector, and
the records are committed in a Merkle tree. A changed candidate in one record, a swap of
adjacent records, or one omitted record is detected. For a fixed nonzero two-prompt
residual, two challenges over $\mathbb F_{257}$ accept 3 of 100,000 trials, consistent
with the exact probability $257^{-2}=1.51\times10^{-5}$.

\end{document}